\documentclass[10pt,twocolumn,letterpaper]{article}

\usepackage[pagenumbers]{cvpr} % To force page numbers, e.g. for an arXiv version

\usepackage{xspace}
\newcommand{\ours}{WhereNext\xspace}

\definecolor{overallbg}{HTML}{EFF4FA}
\definecolor{benchmarkbest}{RGB}{218,242,218}
\definecolor{benchmarksecond}{RGB}{255,222,222}
    
\usepackage{colortbl}

\definecolor{cvprblue}{rgb}{0.21,0.49,0.74}
\usepackage[pagebackref,breaklinks,colorlinks,allcolors=cvprblue]{hyperref}

\def\confName{CVPR}
\def\confYear{2027}

\title{WhereNext: A Benchmark for Question-Guided 6-DoF Viewpoint Prediction}

\author{
Fucai Ke$^{*1}$,
Samuel Ethan Gan$^{*2}$,
Boying Li$^{1}$,
Yit Hong Choo$^{3}$ \\
Zifeng Yuan$^{4}$,
Shuo Huang$^{1}$,
Hamid Rezatofighi$^{1}$ \\[3pt]
{\small
$^{1}$Monash University \quad
$^{2}$Deakin University \quad
$^{3}$Swinburne University of Technology \quad
$^{4}$National University of Singapore}\\[2pt]
{\ttfamily\small * Equal contribution \quad fucai.ke@monash.edu \quad samuel.gan@deakin.edu.au}
}

\begin{document}

\twocolumn[{%
\renewcommand\twocolumn[1][]{#1}%
\maketitle

\begin{center}
    \captionsetup{type=figure}
    \includegraphics[width=\textwidth]{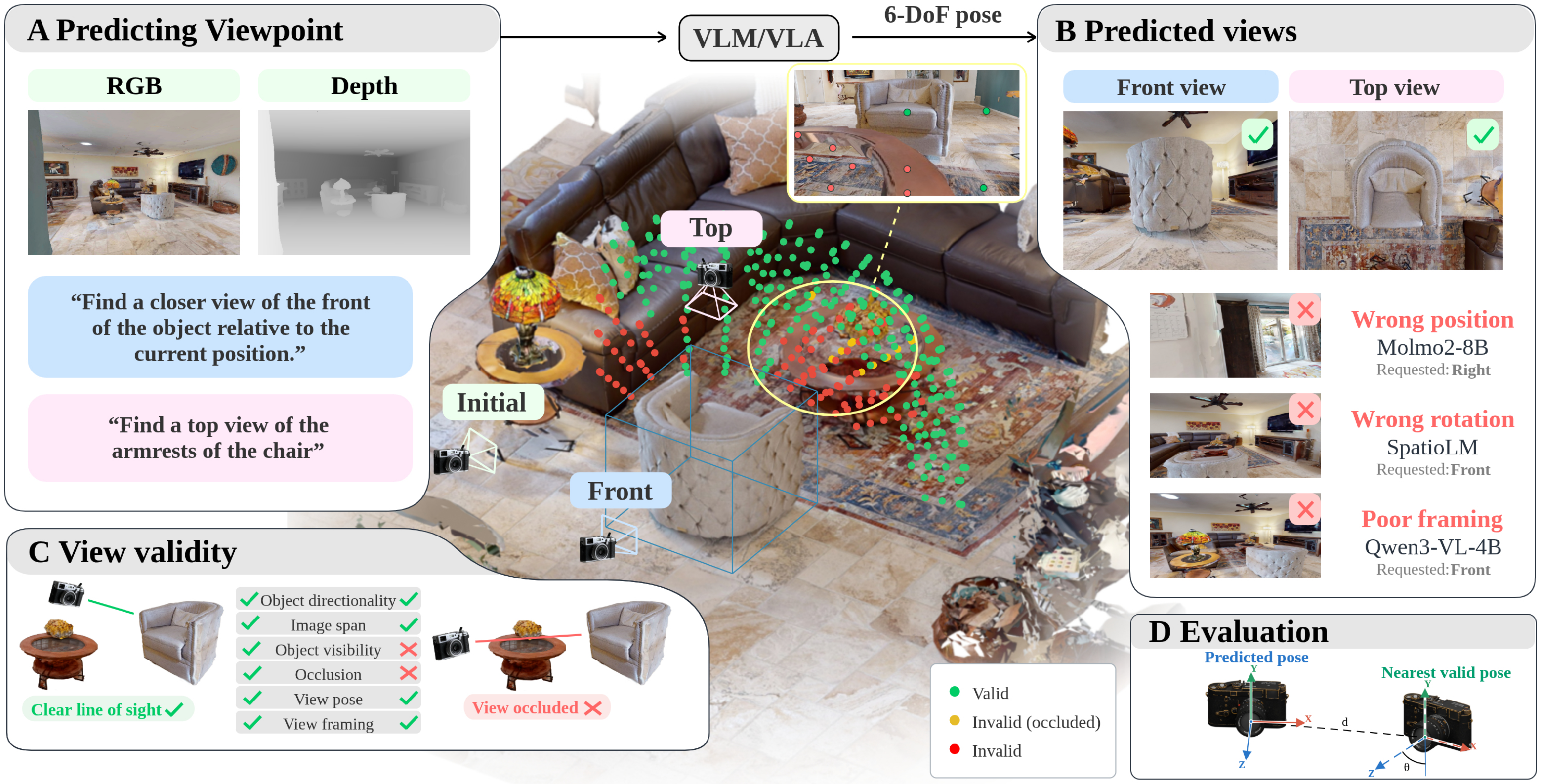}
    \captionof{figure}{\textbf{Overview of WhereNext.} A benchmark for Question-guided 6-DoF viewpoint prediction. Given an observation and a question, a model predicts a relative camera pose that reveals the requested view. Geometrically verified pose sets support ideal-view supervision and evaluation of position and orientation.}
    \label{fig:overview_alternative}
\end{center}
}]

\begin{abstract}
Active perception requires determining where to move and how to orient to acquire task-relevant visual evidence. Requests such as ``look behind the object'' convey an observation intent but leave the precise viewing geometry unresolved. We formulate Question-Guided 6-DoF Viewpoint Prediction: predicting a continuous 3D position and orientation from a single RGB-D observation and a natural-language request to inspect a specified object side. We introduce \ours, a benchmark and training dataset built primarily from real-world 3D scenes, comprising 48,541 queries spanning 28,010 unique objects. Candidate poses are geometrically verified for the requested side, framing, visibility, and obstacle clearance. Position and orientation metrics accommodate multiple valid solutions. We evaluate over 40 model configurations and establish baselines through supervised fine-tuning, VLA adaptation, and geometric-reward reinforcement learning. Our experiments reveal near-zero success for most pretrained models, substantial but uneven gains from dedicated learning, and model-dependent scaling benefits. Several trained direct predictors outperform tested pretrained agentic pipelines at lower inference cost, while using fewer observations. We further demonstrate autonomous observation by integrating predicted poses with trajectory planning. These findings expose a substantial gap in fine-grained observation grounding and establish a benchmark for learning this capability.

\end{abstract}
\section{Introduction}
\label{sec:intro}

Consider a robot asked, ``What is written on the back of that sign?'' The current image may reveal the sign while concealing the information needed to answer the question. A useful response therefore requires deciding where to observe next. ``Move behind the sign'' expresses a reasonable observation intent, but remains geometrically underspecified. The robot must still determine the camera's horizontal position, height, distance from the sign, and viewing orientation. Reaching a location near the sign does not ensure that the required information is visible. Humans routinely coordinate their position and gaze to acquire such evidence. Enabling robots to do the same requires translating semantic observation goals into precise spatial targets, a fundamental capability that connects visual planning to embodied execution~\cite{wangPlanningViews2026,ke2026view2space,wang2026mindcube,bajcsy1988activeperception,datta2026aris}. 

% motivate the benchmark.
Existing benchmarks assess related capabilities, but do not directly isolate this grounding problem. Navigation benchmarks typically evaluate destination reaching along traversable ground surfaces, using either predefined navigation graphs or movement through continuous navigable space~\cite{anderson2018vln, krantz2020nav_graph, krantz2021waypoint, hong2022vln_bridge}. Even when waypoints are predicted continuously, reaching them does not ensure that the camera's height, distance, and orientation reveal the requested object surface. Reading the back of a sign requires an unobstructed view from the requested side, at a suitable distance and camera orientation. Embodied question answering and question-guided exploration evaluate evidence acquisition through downstream answers~\cite{das2018embodied, chen2026seek, sakamoto2026e3vsbench, ren2024exploreuntilconfident}, but answer accuracy alone does not isolate the ability to determine such viewing geometry. This motivates explicitly learning and evaluating observation requirements at the level of 6-DoF poses, with fine-grained criteria for the requested side, framing, and visibility.

On the modeling side, existing approaches acquire useful views through geometric view planning, iterative visual feedback, or language-conditioned camera pose prediction~\cite{bircher2016receding, wangPlanningViews2026, sun2026lime}. We focus on fine-grained geometric grounding: predicting a continuous 6-DoF pose that reveals a specifically requested object side with suitable framing and visibility, given a single RGB-D observation and a natural-language request.
To investigate this capability, we introduce \ours, a benchmark and training dataset for \textit{Question-Guided 6-DoF Viewpoint Prediction}. Given an RGB-D observation and a language request indicating an object side to inspect, models predict a continuous position and orientation relative to the initial viewpoint, accounting for object size, viewing distance, and occlusion. Built primarily from real-world 3D scene datasets~\cite{dai2017scannet,ramakrishnan2021habitatmatterport,khanna2023habitat,straub2019replica,wald2019rio,chang2017matterport3d}, \ours provides $43,082$ object-side queries and $5,459$ intrinsic-side queries.  For each request, we sample candidate viewpoints across distances, azimuths, and elevations around the target, with distances adapted to its size. Using the underlying scene geometry, we verify that candidates for the requested side maintain obstacle clearance, fully frame the target at a suitable image scale, and limit external occlusion, measured by comparing target-only and full-scene ray intersections (Fig.~\ref{fig:overview_alternative}). Each request is associated with a set of geometrically verified poses, allowing evaluation to accommodate multiple valid solutions. We measure position accuracy, orientation accuracy conditioned on position success, and joint pose success to distinguish whether models can both locate a suitable viewpoint and orient the camera appropriately.

Our evaluation of over 40 model configurations reveals a substantial gap between existing capabilities and reliable observation pose prediction. Most pretrained VLMs, including spatially specialized models, achieve near-zero overall success~\cite{tan2026robobrain, zhou2025roborefer, bai2025qwen3vl, wu2024deepseekvl2, clark2026molmo2, cai2025scaling, jiang2024mantis, wu2026spatiolm}. Supervised fine-tuning, VLA adaptation, and geometric-reward reinforcement learning substantially improve performance, but gains vary across models and training regimes, and reliable pose prediction remains unresolved. We also compare trained direct predictors with pretrained agentic pipelines that iteratively adjust viewpoints using movement tools and visual feedback. Despite additional observations and higher inference costs, these pipelines underperform several trained direct predictors, highlighting the value of task-specific learning. Finally, we demonstrate how predicted observation poses can guide navigation through integration with trajectory planning.
Our contributions are threefold:
\begin{itemize}
    % new benchmark
    \item \textbf{New benchmark.} We formalize Question-Guided 6-DoF Viewpoint Prediction and introduce \ours, a large-scale training dataset and benchmark with an evaluation protocol that applies fine-grained geometric criteria while accommodating multiple valid observation poses.

    % new baseline.
    \item \textbf{Extensive experiments and new baselines.} We benchmark diverse VLMs and establish baselines through supervised fine-tuning, VLA adaptation, and geometric-reward reinforcement learning.
    % new finding.
    \item \textbf{New findings.} We characterize capability gaps and model/data scaling, show that trained direct predictors outperform tested pretrained agentic pipelines at lower inference cost, and demonstrate autonomous observation through trajectory planning.
\end{itemize}
\section{Related work}\label{sec:related}

\paragraph{Visual reasoning and spatial grounding.} Visual reasoning and spatial intelligence study reasoning over provided observations~\cite{ke2025explain,ke2024hydra,ke2025dwim,du2026weatherreasonseg,zhou2025roborefer}. Moving toward embodied interaction, ENACT~\cite{wang2026enact} probes action-effect understanding, Theory of Space~\cite{zhang2026theory} examines spatial belief construction through active exploration, and ESI-Bench~\cite{hong2026esi} evaluates action selection for acquiring question-relevant evidence. These efforts motivate grounding semantic observation strategies in explicit spatial targets, specifying both where to observe from and how to orient.

\paragraph{Active perception and view planning.}
Active perception motivates selecting viewpoints that reveal task-relevant evidence. Geometric next-best-view planning optimizes exploration gain~\cite{bircher2016receding}, while E3VS-Bench~\cite{sakamoto2026e3vsbench} and Seek-and-View~\cite{chen2026seek} study question-driven evidence acquisition. ViewSuite~\cite{wangPlanningViews2026} examines camera-action composition, and LIME~\cite{sun2026lime} learns intent-aware camera pose generation from egocentric video. Our benchmark focuses on grounding explicitly requested object sides in geometrically valid observation poses. Inspecting a television's back, for example, requires resolving the intended side in the appropriate reference frame and jointly choosing camera position and orientation to reveal that surface. We formalize these requirements under viewer-relative and intrinsic conventions, together with framing, visibility, and clearance constraints. \ours provides training data and a unified evaluation protocol from a single RGB-D view, using geometrically verified pose sets to assess satisfaction of these requirements while accommodating multiple valid solutions independently of trajectory planning and control.

\section{Methodology}
\label{sec:methodology}

\paragraph{Task Definition.}
\label{sec:task_definition}
Given an initial RGB image $I_0$, its aligned depth map $D_0$, and a natural-language observation request $q$, a model predicts a target 6-DoF observation pose:
$(\hat{\mathbf{t}}, \hat{\mathbf{R}})= f_{\theta}(I_0, D_0, q)$, where $\hat{\mathbf{t}}\in\mathbb{R}^{3}$ is the target position
and $\hat{\mathbf{R}}\in SO(3)$ is the target orientation,
both expressed in the initial viewpoint's coordinate frame. This defines where to observe from and which direction to face to acquire the requested visual evidence.
In \ours, each request identifies a target object and specifies the side to observe. The model predicts the pose directly from the input, without predefined candidate viewpoints or complete scene geometry. We evaluate whether this pose satisfies the observation request, independently of the trajectory planning and control required to reach it.

\paragraph{Observation Requests.}
\label{sec:observation_requests}
Each request identifies a target object and one of six sides to observe: front, back, left, right, top, or bottom. We define two reference conventions.
\textbf{Viewer-relative requests} define front, back, left, and right from the initial view perspective.
\textbf{Intrinsic requests} refer to the object's own front, back, left, and right, and apply to objects with an identifiable canonical orientation. Both conventions define top and bottom using gravity. The side convention determines the requested view; predicted poses remain relative to the initial camera. Detailed side-assignment procedures are provided in the supplementary material.

\subsection{Dataset Construction \& Statistics}
\label{sec:dataset_construction}
\begin{figure}[t]
    \centering
    \begin{minipage}[t]{0.45\textwidth}
        \centering
        \includegraphics[width=\linewidth]{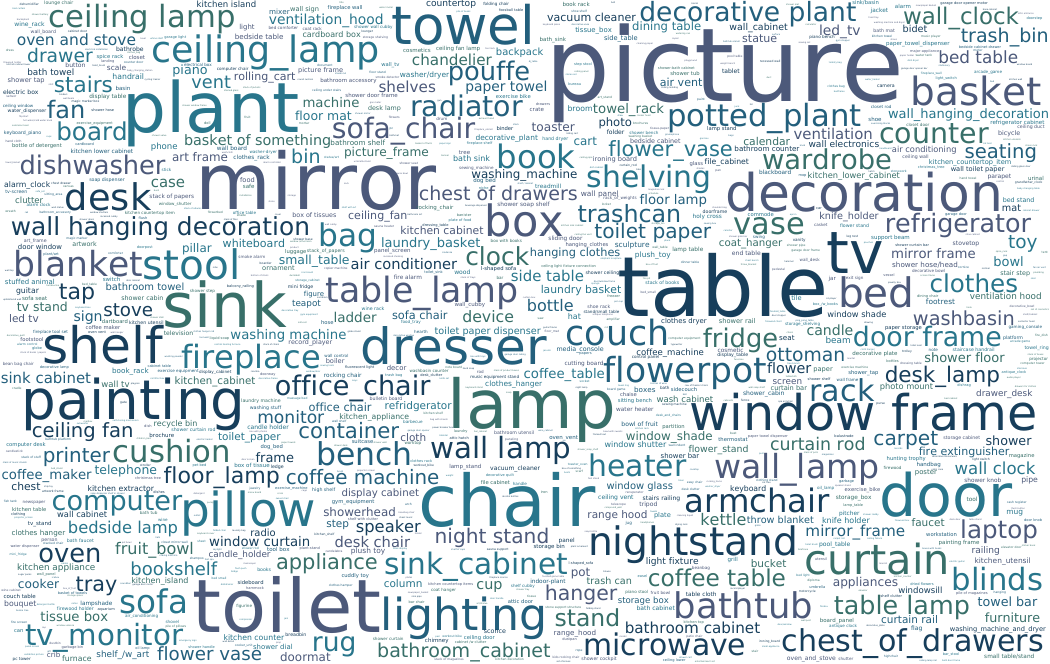}
        % \par\small (a) Full dataset.\\ 28,010 objects; 1,143 categories.
    \end{minipage}\hfill
    \caption{Category frequencies in the full dataset.}
    \label{fig:experimental_dataset_wordmaps}
    \vspace{-1em}
\end{figure}
We construct \ours primarily from real-world 3D scene reconstructions in ScanNet~\cite{dai2017scannet}, HM3D~\cite{ramakrishnan2021habitatmatterport}, MP3D~\cite{chang2017matterport3d}, Replica~\cite{straub2019replica}, and 3RScan~\cite{wald2019rio}, supplemented by synthetic scenes from HSSD~\cite{khanna2023habitat}. Using Habitat-Sim~\cite{savva2019habitat}, we render initial RGB-D observations of target objects and construct side-specific observation requests. We exclude structural and uninformative object categories. We partition scenes within each source dataset into disjoint training and test sets, keeping all objects and queries from the same scene in a single split.

For each target object, we obtain a gravity-aligned oriented bounding box and sample initial RGB-D observations that satisfy framing, visibility, and clearance checks. We then sample candidate target positions at multiple distances, azimuths, and elevations around the object, orienting each viewpoint toward its center. Sampling distances adapt to the object's size to obtain close views suitable for inspection. Candidates are grouped by observation direction to support side-specific requests. 

We geometrically verify each candidate for spatial validity and observation quality. Valid viewpoints lie within the scene and maintain clearance from surrounding geometry. They fully frame the target bounding box, which must span 50-100\% of the image width or height, and permit at most 15\% external occlusion. Occlusion is measured by comparing target-only and full-scene ray intersections. We retain requests with sufficient valid candidates in the corresponding observation directions. Each request therefore admits a set of acceptable poses. For training, we select one reference pose by prioritizing low occlusion, suitable framing, and obstacle clearance; evaluation uses full valid pose set.

Geometric verification is followed by multi-stage quality screening. Qwen3-VL-8B-Instruct~\cite{bai2025qwen3vl} checks reconstruction quality and whether object sides are distinguishable. GPT-6 Luna~\cite{openai2026gpt6luna} additionally reviews test examples for target identifiability and side-view suitability, followed by human spot checks of the retained data. To construct intrinsic requests, we estimate intrinsic sides using OrientAnythingV2~\cite{wang2026orient} across multiple views and retain objects with consistent estimates.

The resulting dataset contains 43,082 viewer-relative queries and 5,459 intrinsic queries, each pairing a target object with a usable observation side. Table~\ref{tab:dataset_overview} summarizes the object counts and training/test splits. The dataset contains 28,010 unique objects spanning 1,143 categories, as illustrated in Figure~\ref{fig:experimental_dataset_wordmaps}. Detailed source and side distributions, along with sampling and quality-control procedures, are provided in the supplementary material.

\begin{table}[t]
    \centering
    \small
    \setlength{\tabcolsep}{4pt}
    \renewcommand{\arraystretch}{0.9}
    \caption{Dataset overview.}
    \vspace{-0.5em}
    \label{tab:dataset_overview}
    \resizebox{0.9\columnwidth}{!}{%
    \begin{tabular}{@{}lrrrrrr@{}}
        \toprule
        & \multicolumn{3}{c}{Objects} & \multicolumn{3}{c}{Queries} \\
        \cmidrule(lr){2-4}\cmidrule(lr){5-7}
        Source & Train & Test & All & Train & Test & All \\
        \midrule
        HM3D~\cite{ramakrishnan2021habitatmatterport,yadav2023habitatmatterport} & 11,850 & 1,827 & 13,677 & 18,705 & 2,846 & 21,551 \\
        HSSD~\cite{khanna2023habitat} & 7,213 & 1,923 & 9,136 & 14,175 & 3,722 & 17,897 \\
        MP3D~\cite{chang2017matterport3d} & 2,839 & 318 & 3,157 & 5,039 & 517 & 5,556 \\
        ScanNet~\cite{dai2017scannet} & 708 & 122 & 830 & 1,338 & 219 & 1,557 \\
        Replica~\cite{straub2019replica} & 85 & 40 & 125 & 150 & 63 & 213 \\
        3RScan~\cite{wald2019rio} & 989 & 96 & 1,085 & 1,616 & 151 & 1,767 \\
        \midrule
        \textbf{Total} & \textbf{23,684} & \textbf{4,326} & \textbf{28,010} & \textbf{41,023} & \textbf{7,518} & \textbf{48,541} \\
        \bottomrule
    \end{tabular}
    }
    \vspace{-0.5em}
\end{table}

\subsection{Evaluation Protocol}
\label{sec:evaluation_protocol}

% We evaluate one query per usable object side, excluding initial views with competing same-category instances.
We evaluate VLMs and adapted VLAs on the same test queries using a unified 6-DoF pose evaluation protocol. VLMs output structured numerical poses, while VLAs predict poses through adapted action experts. Predictions are transformed into world coordinates and compared against valid viewpoints for the requested side. Full prompts, output formats, and coordinate conventions are provided in the supplementary material.

\textbf{Position validity.}
Let $d_{+}$ and $d_{-}$ denote the distances from the predicted position to the nearest valid and invalid sampled positions, respectively. A position is correct if
\begin{equation}
    d_{+} \leq \epsilon_p
    \quad \text{and} \quad
    d_{+} \leq d_{-},
    \qquad \epsilon_p = 0.10\,\mathrm{m}.
\end{equation}
This criterion requires proximity to a valid view without being closer to an invalid view.

\textbf{Orientation validity.}
For a valid predicted position, we compare its orientation with that of the nearest valid reference pose. Given their unit quaternions $\hat{\mathbf q}$ and $\mathbf q_{\mathrm{ref}}$, the angular error is
\begin{equation}
    e_r = \frac{360}{\pi}\arccos\!\left(
    \left|\hat{\mathbf q}^{\top}\mathbf q_{\mathrm{ref}}\right|
    \right).
\end{equation}
Orientation succeeds when $e_r \leq \epsilon_r$, where
$\epsilon_r \approx 18.435^{\circ}$ is derived by the camera field of view and framing requirements.
This criterion measures full 3D orientation, including roll.

We report position accuracy, orientation accuracy conditioned on position success, and overall pose success, which requires both criteria to hold. Malformed outputs and predictions declaring the target unreachable count as failures. Validity is assessed against the sampled viewpoint field; reference-set construction and implementation details are provided in the supplementary material.

\section{Experimental Implementation}
\label{sec:experimental}
In this section, we investigate the capability gap and learnability of single-step observation pose prediction. Our evaluation examines pretrained models and task-adapted VLMs and VLAs, with analyses of supervision, reinforcement learning and model scale. Comparisons with agentic inference assess whether repeated interaction offers an advantage over trained direct prediction in accuracy and computational cost. Qualitative analyses and navigation demonstrations illustrate remaining failures and practical applications. Implementation details are provided in the appendix.

\subsection{Zero-Shot Viewpoint Prediction}

\begin{table*}[ht!]
    \centering
    \scriptsize
    \setlength{\tabcolsep}{2pt}
    \renewcommand{\arraystretch}{1.0}
    \caption{Zero-shot baselines on relative and intrinsic queries. \textbf{Bold}/\underline{underline}: best/second-best. Rotation metrics are computed only when the predicted position is within 0.1m of a valid pose. Models with no valid predictions are reported with $\infty$ error and $0$ accuracy.}
    \label{tab:regular_benchmark_answer_only}
    \begin{tabular}{@{}lcccc >{\columncolor{overallbg}}r @{\hspace{7pt}}cccc >{\columncolor{overallbg}}r @{}}
        \toprule
        & \multicolumn{5}{c}{\textbf{(a) Relative side}} & \multicolumn{5}{c}{\textbf{(b) Intrinsic side}} \\
        \cmidrule(lr){2-6}\cmidrule(lr){7-11}
        & \multicolumn{2}{c}{Error (mean) $\downarrow$} & \multicolumn{3}{c}{Accuracy (\%) $\uparrow$} & \multicolumn{2}{c}{Error (mean) $\downarrow$} & \multicolumn{3}{c}{Accuracy (\%) $\uparrow$} \\
        \cmidrule(lr){2-3}\cmidrule(lr){4-6}\cmidrule(lr){7-8}\cmidrule(lr){9-11}
        Model & Position (m) & Rotation ($^{\circ}$) & Position & Rotation & Overall & Position (m) & Rotation ($^{\circ}$) & Position & Rotation & Overall \\
        \midrule
        \multicolumn{11}{l}{\textit{Spatial models}} \\

        Cosmos-Reason2-2B~\cite{nvidia2025cosmosreason2} & 1.663 & 44.46 & 1.74 & 26.55 & 0.46 & 1.796 & 57.42 & 1.94 & 15.00 & 0.29 \\
        Cosmos-Reason2-8B~\cite{nvidia2025cosmosreason2} & 0.941 & 64.14 & 3.13 & 17.24 & 0.54 & 1.136 & 49.06 & 1.74 & 27.78 & 0.48 \\
        MindCube-RawQA-SFT~\cite{wang2026mindcube} & $\infty$ & $\infty$ & 0.00 & 0.0 & 0.00 & $\infty$ & $\infty$ & 0.00 & 0.0 & 0.00 \\
        MindCube-RL-Plain~\cite{wang2026mindcube} & 1.461 & 108.52 & 0.35 & 0.00 & 0.00 & 1.433 & 106.05 & 1.36 & 0.00 & 0.00 \\
        RoboBrain2~\cite{team2025robobrain} & 1.786 & 41.78 & 0.02 & 0.00 & 0.00 & 1.949 & $\infty$ & 0.00 & 0.0 & 0.00 \\
        RoboBrain2.5-4B~\cite{tan2026robobrain} & 1.077 & 53.04 & 6.11 & 19.19 & 1.17 & 1.501 & 42.60 & 4.36 & 24.44 & 1.06 \\
        RoboBrain2.5-8B-NV~\cite{tan2026robobrain} & \textbf{0.549} & 47.27 & \underline{6.28} & 24.57 & 1.54 & \textbf{0.662} & 45.88 & 5.13 & 22.64 & 1.16 \\
        RoboRefer-2B~\cite{zhou2025roborefer} & $\infty$ & $\infty$ & 0.00 & 0.0 & 0.00 & $\infty$ & $\infty$ & 0.00 & 0.0 & 0.00 \\
        RoboRefer-8B~\cite{zhou2025roborefer} & $\infty$ & $\infty$ & 0.00 & 0.0 & 0.00 & $\infty$ & $\infty$ & 0.00 & 0.0 & 0.00 \\
        SenseNova-SI-InternVL3-2B~\cite{cai2025scaling} & 0.990 & 54.04 & 5.46 & 30.51 & 1.67 & 1.091 & 49.75 & \textbf{7.26} & 32.00 & \underline{2.32} \\
        SenseNova-SI-InternVL3-8B~\cite{cai2025scaling} & 1.101 & 56.20 & 1.62 & 9.52 & 0.15 & 1.217 & 64.65 & 1.16 & 0.00 & 0.00 \\
        SenseNova-SI-Qwen2.5-3B~\cite{cai2025scaling} & 1.473 & 66.02 & 1.70 & 7.27 & 0.12 & 1.572 & 52.42 & 1.84 & 0.00 & 0.00 \\
        SenseNova-SI-Qwen3-8B~\cite{cai2025scaling} & 1.049 & 64.46 & 3.18 & 18.45 & 0.59 & 0.998 & 61.84 & 2.61 & 11.11 & 0.29 \\
        Spatial-MLLM~\cite{wu2025spatialmllm} & $\infty$ & $\infty$ & 0.00 & 0.0 & 0.00 & $\infty$ & $\infty$ & 0.00 & 0.0 & 0.00 \\
        Spatial-SSRL-3B~\cite{liu2025spatialssrl} & 1.276 & \underline{3.72} & 0.49 & \textbf{100.00} & 0.49 & 1.490 & 16.68 & 0.68 & 57.14 & 0.39 \\
        Spatial-SSRL-7B~\cite{liu2025spatialssrl} & 1.570 & 91.14 & 0.79 & 0.00 & 0.00 & 1.792 & 94.51 & 0.87 & 0.00 & 0.00 \\
        Spatial-SSRL-Qwen3-4B~\cite{liu2025spatialssrl} & 1.159 & 44.71 & 1.09 & 22.54 & 0.25 & 1.197 & 44.85 & 3.48 & 16.67 & 0.58 \\
        SpatialReasoner-7B~\cite{ma2025spatialreasoner} & 1.531 & 92.65 & 0.51 & 3.03 & 0.02 & 1.523 & 90.52 & 0.97 & 0.00 & 0.00 \\
        SpatialThinker-3B~\cite{batra2025spatialthinker} & 1.687 & 40.56 & 0.25 & 18.75 & 0.05 & 1.841 & 36.72 & 0.39 & 25.00 & 0.10 \\
        SpatialThinker-7B~\cite{batra2025spatialthinker} & 1.618 & 114.05 & 0.26 & 0.00 & 0.00 & 1.868 & 129.06 & 0.19 & 0.00 & 0.00 \\
        SpatioLM-perception~\cite{wu2026spatiolm} & 1.352 & 6.50 & 0.03 & \textbf100.00 & 0.03 & 1.480 & $\infty$ & 0.00 & 0.0 & 0.00 \\
        SpatioLM-understanding~\cite{wu2026spatiolm} & 1.044 & 50.16 & 3.99 & 10.81 & 0.43 & 0.880 & 63.91 & \underline{6.58} & 4.41 & 0.29 \\

        LIME (RGB only)~\cite{sun2026lime} & 0.936 & 15.94 & 4.72 & 67.97 & \underline{3.21} & 1.129 & 14.18 & 2.71 & \underline{82.14} & 2.23 \\
        \midrule
        \multicolumn{11}{l}{\textit{General VLMs}} \\
        DeepSeek-VL2-Small~\cite{wu2024deepseekvl2} & 1.215 & 9.19 & 1.05 & \underline{86.76} & 0.91 & 1.419 & \underline{5.69} & 0.77 & \textbf100.00 & 0.77 \\
        Gemma 3-12B~\cite{team2025gemma} & 1.439 & 125.25 & 0.05 & 0.00 & 0.00 & 1.887 & $\infty$ & 0.00 & 0.0 & 0.00 \\
        Gemma 3-4B~\cite{team2025gemma} & 2.951 & 147.53 & 0.15 & 0.00 & 0.00 & 2.923 & 126.80 & 0.68 & 0.00 & 0.00 \\
        Idefics2-8B~\cite{laurencon2024what} & 1.220 & \textbf{3.71} & 0.40 & \textbf{100.00} & 0.40 & 1.418 & \textbf{2.51} & 0.39 & \textbf100.00 & 0.39 \\
        InternVL3-8B~\cite{zhu2025internvl3} & 1.852 & 92.57 & 0.03 & 0.00 & 0.00 & 2.165 & $\infty$ & 0.00 & 0.0 & 0.00 \\
        MANTIS-8B-SigLIP~\cite{jiang2024mantis} & $\infty$ & $\infty$ & 0.00 & 0.0 & 0.00 & $\infty$ & $\infty$ & 0.00 & 0.0 & 0.00 \\
        Molmo2-4B~\cite{clark2026molmo2} & 1.059 & 91.05 & 3.69 & 0.00 & 0.00 & 0.998 & 60.59 & 5.13 & 0.00 & 0.00 \\
        Molmo2-8B~\cite{clark2026molmo2} & \underline{0.831} & 62.33 & 2.91 & 5.29 & 0.15 & \underline{0.799} & 65.29 & 4.94 & 1.96 & 0.10 \\
        Qwen2.5-VL-7B-Instruct~\cite{bai2025qwen25vl} & 1.793 & $\infty$ & 0.00 & 0.0 & 0.00 & 2.115 & $\infty$ & 0.00 & 0.0 & 0.00 \\
        Qwen3-VL-2B-Instruct~\cite{bai2025qwen3vl} & 1.234 & \textbf{3.71} & 0.40 & \textbf{100.00} & 0.40 & 1.435 & \textbf{2.51} & 0.39 & \textbf{100.00} & 0.39 \\
        Qwen3-VL-2B-Thinking~\cite{bai2025qwen3vl} & $\infty$ & $\infty$ & 0.00 & 0.0 & 0.00 & $\infty$ & $\infty$ & 0.00 & 0.0 & 0.00 \\
        Qwen3-VL-4B-Instruct~\cite{bai2025qwen3vl} & 0.877 & 35.34 & 4.46 & 34.60 & 1.54 & 1.307 & 50.14 & 3.00 & 9.68 & 0.29 \\
        Qwen3-VL-4B-Thinking~\cite{bai2025qwen3vl} & $\infty$ & $\infty$ & 0.00 & 0.0 & 0.00 & $\infty$ & $\infty$ & 0.00 & 0.0 & 0.00 \\
        Qwen3-VL-8B-Instruct~\cite{bai2025qwen3vl} & 1.123 & 64.89 & 3.13 & 7.88 & 0.25 & 1.608 & 73.44 & 2.52 & 3.85 & 0.10 \\
        Qwen3-VL-8B-Thinking~\cite{bai2025qwen3vl} & $\infty$ & $\infty$ & 0.00 & 0.0 & 0.00 & $\infty$ & $\infty$ & 0.00 & 0.0 & 0.00 \\
        Qwen3.5-2B-Instruct & 1.270 & 28.28 & 0.59 & 71.05 & 0.42 & 1.489 & 24.88 & 0.58 & 66.67 & 0.39 \\
        Qwen3.5-4B-Instruct & 1.200 & 77.21 & 1.59 & 9.71 & 0.15 & 1.474 & 91.65 & 0.68 & 0.00 & 0.00 \\
        Qwen3.5-4B-Thinking & 0.972 & $\infty$ & 0.00 & 0.0 & 0.00 & 0.950 & $\infty$ & 0.00 & 0.0 & 0.00 \\
        Qwen3.5-9B-Instruct & 0.979 & 27.25 & 3.78 & 50.61 & 1.91 & 1.546 & 48.68 & 1.55 & 37.50 & 0.58 \\
        SmolVLM2-2.2B-Instruct & $\infty$ & $\infty$ & 0.00 & 0.0 & 0.00 & $\infty$ & $\infty$ & 0.00 & 0.0 & 0.00 \\
        \midrule
        \multicolumn{11}{l}{\textit{Closed-source VLMs}} \\
        GPT-6 Luna (low reasoning)~\cite{openai2026gpt6luna} & 0.931 & 33.74 & \textbf{10.53} & 47.88 & \textbf{5.04} & 1.531 & 38.28 & 6.49 & 40.30 & \textbf{2.61} \\
        \bottomrule
    \end{tabular}
\end{table*}

We evaluate over $40$ pretrained model configurations spanning general-purpose VLMs, spatially specialized models, and a closed-source model to assess whether viewpoint prediction emerges without task-specific training. All models receive an initial RGB-D observation and an observation request, and directly predict a relative 6-DoF pose. Note that rotation accuracy is conditioned on position success and is computed only for predictions that satisfy the position criterion. Inference settings and prompts are provided in the supplementary material.

Table~\ref{tab:regular_benchmark_answer_only} reveals near-zero overall success for most models, including those specialized for spatial reasoning. GPT-6 Luna~\cite{openai2026gpt6luna} achieves the highest zero-shot success rates of 5.04\% and 2.61\% on the relative and intrinsic evaluations, respectively. All evaluated open-weight models remain below 3.3\% on
relative requests and 2.5\% on intrinsic requests. Spatial specialization therefore does not consistently translate into accurate observation pose prediction.

Position prediction is a major bottleneck: no zero-shot configuration exceeds 10.53\% position accuracy on relative requests or 7.26\% on intrinsic requests. Even when a valid position is predicted, incorrect orientation often prevents overall success. For example, RoboBrain2.5-8B-NV~\cite{tan2026robobrain} achieves 6.28\% position accuracy on relative requests, but only 24.57\% of these predictions pass the orientation criterion, reducing overall success to 1.54\%. Conversely, high conditional orientation accuracy can reflect only a small number of position-valid predictions and should not be interpreted as reliable pose prediction. These results expose difficulties in both locating a valid observation position and orienting toward the requested evidence, motivating task-specific learning.

\subsection{Learning to Predict Observation Poses}
The low zero-shot success rates raise the question of whether dedicated training can establish this capability. We investigate supervised adaptation of VLMs~\cite{bai2025qwen3vl,cai2025scaling,liu2025spatialssrl,qwen35unify,team2025gemma,marafioti2025smolvlm} and VLAs~\cite{pi_05_black,BlackK_RSS_25pi0,kim2025openvla}, followed by reinforcement learning with geometric rewards. Training uses the benchmark's viewer-relative queries from training set; implementation details are provided in the supplementary material.

\begin{table*}[ht!]
    \centering
    \scriptsize
    \setlength{\tabcolsep}{2pt}
    \renewcommand{\arraystretch}{1.05}
    \definecolor{benchmarkbest}{RGB}{218,242,218}
    \definecolor{benchmarksecond}{RGB}{255,222,222}
    \caption{Supervised fine-tuning of VLMs for observation pose prediction. The strongest zero-shot baseline by relative overall accuracy is included for reference. \textbf{Bold}/\underline{underline}: best/second-best. $\Delta$ Relative/Intrinsic: relative/intrinsic accuracy differences (SFT $-$ base).
    }
    \label{tab:trained_vlm_results}
    \begin{tabular*}{\textwidth}{@{\extracolsep{\fill}}lcccc >{\columncolor{overallbg}}r @{\hspace{7pt}}cccc >{\columncolor{overallbg}}c r @{}}
        \toprule
        & \multicolumn{5}{c}{\textbf{(a) Relative side}} & \multicolumn{5}{c}{\textbf{(b) Intrinsic side}} & \\
        \cmidrule(lr){2-6}\cmidrule(lr){7-11}
        & \multicolumn{2}{c}{Error (mean) $\downarrow$} & \multicolumn{3}{c}{Accuracy (\%) $\uparrow$} & \multicolumn{2}{c}{Error (mean) $\downarrow$} & \multicolumn{3}{c}{Accuracy (\%) $\uparrow$} & \\
        \cmidrule(lr){2-3}\cmidrule(lr){4-6}\cmidrule(lr){7-8}\cmidrule(lr){9-11}
        Model & Position (m) & Rotation ($^{\circ}$) & Position & Rotation & Overall & Position (m) & Rotation ($^{\circ}$) & Position & Rotation & Overall & $\Delta$ Relative/intrinsic \\
        \midrule
        \multicolumn{12}{l}{\textit{Best zero-shot baseline}} \\
        GPT-6 Luna (low reasoning)~\cite{openai2026gpt6luna} & 0.931 & 33.74 & 10.53 & 47.88 & 5.04 & 1.531 & 38.28 & 6.49 & 40.30 & 2.61 & --- \\
        \midrule
        \multicolumn{12}{l}{\textit{Base models vs. SFT models}} \\
        \midrule
        Qwen3-VL-2B-Instruct~\cite{bai2025qwen3vl} & 1.234 & \textbf{3.71} & 0.40 & \textbf{100.00} & 0.40 & 1.435 & \textbf{2.51} & 0.39 & \textbf{100.00} & 0.39 & --- \\
        Qwen3-VL-2B-Instruct (SFT) & 0.349 & 16.97 & 31.12 & 69.23 & 21.54 & 0.524 & 17.49 & 26.72 & 69.57 & 18.59 & +21.14/+18.20 \\
        
        \midrule
        Qwen3-VL-4B-Instruct~\cite{bai2025qwen3vl} & 0.877 & 35.34 & 4.46 & 34.60 & 1.54 & 1.307 & 50.14 & 3.00 & 9.68 & 0.29 & --- \\
        Qwen3-VL-4B-Instruct (SFT) & 0.254 & 13.81 & 43.87 & 80.32 & 35.24 & 0.495 & 14.13 & 34.37 & 82.54 & 28.36 & +33.69/+28.07 \\
        
        \midrule
        SenseNova-SI-InternVL3-2B~\cite{cai2025scaling} & 0.990 & 54.04 & 5.46 & 30.51 & 1.67 & 1.091 & 49.75 & 7.26 & 32.00 & 2.32 & --- \\
        SenseNova-SI-InternVL3-2B (SFT) & 0.470 & 19.57 & 21.43 & 63.74 & 13.66 & 0.567 & 20.58 & 18.20 & 64.89 & 11.81 & +12.00/+9.49 \\

        \midrule
        Spatial-SSRL-Qwen3-4B~\cite{liu2025spatialssrl} & 1.159 & 44.71 & 1.09 & 22.54 & 0.25 & 1.197 & 44.85 & 3.48 & 16.67 & 0.58 & --- \\
        Spatial-SSRL-Qwen3-4B (SFT) & 0.247 & 13.96 & \underline{44.81} & 78.80 & \underline{35.31} & 0.493 & 15.24 & 34.37 & 77.18 & 26.52 & +35.07/+25.94 \\
        
        \midrule
        SmolVLM2-2.2B-Instruct~\cite{marafioti2025smolvlm} & $\infty$ & $\infty$ & 0.00 & 0.0 & 0.00 & $\infty$ & $\infty$ & 0.00 & 0.0 & 0.00 & --- \\
        SmolVLM2-2.2B-Instruct (SFT) & 0.600 & 13.70 & 14.71 & 78.93 & 11.61 & 0.804 & 14.19 & 9.78 & 71.29 & 6.97 & +11.61/+6.97 \\
        \midrule
        Molmo2-4B~\cite{clark2026molmo2} & 1.059 & 91.05 & 3.69 & 0.00 & 0.00 & 0.998 & 60.59 & 5.13 & 0.00 & 0.00 & --- \\
        Molmo2-4B (SFT) & \textbf{0.199} & 14.79 & 42.90 & 78.11 & 33.51 & \textbf{0.318} & 13.43 & \underline{36.59} & 81.22 & \underline{29.72} & +33.51/+29.72 \\
        
        \midrule
        Gemma 3-4B~\cite{team2025gemma} & 2.951 & 147.53 & 0.15 & 0.00 & 0.00 & 2.923 & 126.80 & 0.68 & 0.00 & 0.00 & --- \\
        Gemma 3-4B (SFT) & 0.441 & 23.58 & 22.28 & 51.63 & 11.50 & 0.644 & 27.46 & 15.97 & 44.85 & 7.16 & +11.50/+7.16 \\

        \midrule
        Qwen3.5-2B-Instruct~\cite{qwen35unify} & 1.270 & 28.28 & 0.59 & 71.05 & 0.42 & 1.489 & 24.88 & 0.58 & 66.67 & 0.39 & --- \\
        Qwen3.5-2B-Instruct (SFT) & 0.445 & 16.92 & 26.09 & 68.62 & 17.90 & 0.531 & 19.44 & 22.85 & 66.10 & 15.10 & +17.49/+14.71 \\
        
        \midrule
        Qwen3.5-4B-Instruct~\cite{qwen35unify} & 1.200 & 77.21 & 1.59 & 9.71 & 0.15 & 1.474 & 91.65 & 0.68 & 0.00 & 0.00 & --- \\
        Qwen3.5-4B-Instruct (SFT) & 0.331 & 15.98 & 32.31 & 70.45 & 22.76 & 0.456 & 17.32 & 29.04 & 66.00 & 19.17 & +22.61/+19.17 \\

        \midrule
        Qwen3.5-9B-Instruct~\cite{qwen35unify} & 0.979 & 27.25 & 3.78 & 50.61 & 1.91 & 1.546 & 48.68 & 1.55 & 37.50 & 0.58 & --- \\
        Qwen3.5-9B-Instruct (SFT) & \underline{0.247} & \underline{11.19} & \textbf{47.53} & \underline{86.37} & \textbf{41.05} & \underline{0.453} & \underline{12.46} & \textbf{40.56} & \underline{84.01} & \textbf{34.08} & +39.14/+33.49 \\
        \bottomrule
    \end{tabular*}
\end{table*}

\begin{table*}[t]
    \centering
    \scriptsize
    \setlength{\tabcolsep}{2.5pt}
    \renewcommand{\arraystretch}{1.05}
    \definecolor{benchmarkbest}{RGB}{218,242,218}
    \definecolor{benchmarksecond}{RGB}{255,222,222}
    \caption{Supervised fine-tuning of adapted VLAs for observation pose prediction. The strongest zero-shot baseline by relative overall accuracy is included for reference. \textbf{Bold}/\underline{underline}: best/second-best.}
    \label{tab:trained_vla_results}
    \begin{tabular}{@{}l
        cccc >{\columncolor{overallbg}}r
        @{\hspace{7pt}}
        cccc >{\columncolor{overallbg}}r
        @{}}
        \toprule
        & \multicolumn{5}{c}{\textbf{(a) Relative side}} & \multicolumn{5}{c}{\textbf{(b) Intrinsic side}} \\
        \cmidrule(lr){2-6}\cmidrule(lr){7-11}
        & \multicolumn{2}{c}{Error (mean) $\downarrow$} & \multicolumn{3}{c}{Accuracy (\%) $\uparrow$} & \multicolumn{2}{c}{Error (mean) $\downarrow$} & \multicolumn{3}{c}{Accuracy (\%) $\uparrow$} \\
        \cmidrule(lr){2-3}\cmidrule(lr){4-6}\cmidrule(lr){7-8}\cmidrule(lr){9-11}
        Model & Position (m) & Rotation ($^{\circ}$) & Position & Rotation & Overall & Position (m) & Rotation ($^{\circ}$) & Position & Rotation & Overall \\
        \midrule
        \multicolumn{11}{l}{\textit{Best zero-shot baseline}} \\
        GPT-6 Luna (low reasoning)~\cite{openai2026gpt6luna} & 0.931 & 33.74 & 10.53 & 47.88 & 5.04 & 1.531 & 38.28 & 6.49 & 40.30 & 2.61 \\
        \midrule
        \multicolumn{11}{l}{\textit{Trained VLAs: SFT}} \\
        $\pi_0$ & \underline{0.338} & 34.96 & 20.40 & 46.64 & 9.51 & 0.550 & 46.79 & 15.39 & 41.51 & 6.39 \\
        $\pi_{0.5}$ & 0.397 & \textbf{16.57} & \underline{23.30} & \textbf{70.68} & \underline{16.47} & \underline{0.507} & 44.99 & \underline{21.97} & 46.26 & \underline{10.16} \\
        SmolVLA & 0.731 & 27.41 & 8.28 & 35.01 & 2.90 & 0.990 & \textbf{19.42} & 2.90 & \underline{50.00} & 1.45 \\
        MolmoAct2 & 0.423 & \underline{20.04} & 19.86 & \underline{58.07} & 11.53 & 0.555 & \underline{19.51} & 12.97 & \textbf{63.43} & 8.23 \\
        OpenVLA-7B & \textbf{0.239} & 31.16 & \textbf{34.97} & 56.66 & \textbf{19.81} & \textbf{0.446} & 53.74 & \textbf{24.49} & 41.90 & \textbf{10.26}\\
        \bottomrule
    \end{tabular}
\end{table*}

\textbf{Supervised fine-tuning.} We fine-tune VLMs using geometrically verified reference poses, with implementation details provided in the supplementary material. Table~\ref{tab:trained_vlm_results} shows substantial but uneven gains. Newer models such as Molmo2 and Qwen3.5 benefit considerably: Molmo2-4B~\cite{clark2026molmo2} improves from zero overall success to 33.51\% on relative requests and 29.72\% on intrinsic requests, while Qwen3.5-9B~\cite{qwen35unify} achieves the highest success rates of 41.05\% and 34.08\%, respectively. 
% However, supervision is not uniformly effective: Qwen3-VL-4B~\cite{bai2025qwen3vl} remains near its pretrained performance, while SenseNova-SI-InternVL3-2B~\cite{cai2025scaling} deteriorates. 
Explicit pose supervision can therefore establish capabilities largely absent in zero-shot prediction, but its effectiveness depends on the model, and even the strongest predictor fails on more than half of the queries.

\textbf{Adapting VLA models.}
VLAs learn to predict continuous robot action sequences, motivating us to ask whether this capability can be adapted to directly predict a single target observation pose. We therefore adapt $\pi_0$~\cite{BlackK_RSS_25pi0}, $\pi_{0.5}$~\cite{pi_05_black}, SmolVLA~\cite{shukor2025smolvla}, MolmoAct2~\cite{fang2026molmoact2}, and OpenVLA-7B~\cite{kim2025openvla} using the same training queries, with adaptation details provided in the appendix. As shown in Table~\ref{tab:trained_vla_results}, OpenVLA-7B~\cite{kim2025openvla} performs best, achieving 19.81\% relative and 10.26\% intrinsic success, exceeding the strongest zero-shot baseline but remaining below the leading fine-tuned VLMs. Gains are not universal: SmolVLA~\cite{shukor2025smolvla} remains below the zero-shot baseline. Position and orientation also jointly constrain success: on intrinsic requests, OpenVLA-7B's higher position accuracy than $\pi_{0.5}$ is largely offset by lower conditional orientation accuracy, resulting in similar overall success. These results support the feasibility of adapting VLAs to observation pose prediction, but show that their action prediction capabilities do not automatically translate into superior performance.

\begin{table*}[t]
    \centering
    \scriptsize
    \setlength{\tabcolsep}{2pt}
    \renewcommand{\arraystretch}{1.0}
    \definecolor{benchmarkbest}{RGB}{218,242,218}
    \definecolor{benchmarksecond}{RGB}{255,222,222}
    \caption{Reinforcement learning of VLM and adapted VLA for observation pose prediction. The strongest zero-shot baseline by relative overall accuracy is included for reference. \textbf{Bold}/\underline{underline}: best/second-best.}
    \label{tab:trained_rl_results}
    \begin{tabular}{@{}lcccc
    >{\columncolor{overallbg}}r
    @{\hspace{7pt}}cccc >{\columncolor{overallbg}}r @{}}
        \toprule
        & \multicolumn{5}{c}{\textbf{(a) Relative side}} & \multicolumn{5}{c}{\textbf{(b) Intrinsic side}} \\
        \cmidrule(lr){2-6}\cmidrule(lr){7-11}
        & \multicolumn{2}{c}{Error (mean) $\downarrow$} & \multicolumn{3}{c}{Accuracy (\%) $\uparrow$} & \multicolumn{2}{c}{Error (mean) $\downarrow$} & \multicolumn{3}{c}{Accuracy (\%) $\uparrow$} \\
        \cmidrule(lr){2-3}\cmidrule(lr){4-6}\cmidrule(lr){7-8}\cmidrule(lr){9-11}
        Model & Position (m) & Rotation ($^{\circ}$) & Position & Rotation & Overall & Position (m) & Rotation ($^{\circ}$) & Position & Rotation & Overall \\
        \midrule
        \multicolumn{11}{l}{\textit{Best zero-shot baseline}} \\
        GPT-6 Luna (low reasoning)~\cite{openai2026gpt6luna} & 0.931 & 33.74 & 10.53 & 47.88 & 5.04 & 1.531 & 38.28 & 6.49 & 40.30 & 2.61 \\
        \midrule
        \multicolumn{11}{l}{\textit{Trained VLMs: RL}} \\
        Qwen3-VL-2B-Instruct (GRPO) & \underline{0.401} & \textbf{13.90} & \underline{24.95} & \textbf{78.18} & \underline{19.51} & \underline{0.596} & 15.88 & \underline{22.27} & 74.78 & \underline{16.65} \\
        SenseNova-SI-InternVL3-2B (GRPO) & 0.483 & 18.33 & 24.23 & 71.61 & 17.35 & 0.703 & \underline{14.07} & 17.23 & \textbf{82.02} & 14.13 \\
        Qwen3.5-4B-Instruct (GRPO) & \textbf{0.245} & \underline{16.83} & \textbf{42.36} & \underline{74.81} & \textbf{31.69} & \textbf{0.441} & 14.11 & \textbf{33.11} & 78.95 & \textbf{26.14} \\
        \midrule
        \multicolumn{11}{l}{\textit{Trained VLAs: RL}} \\
        SmolVLA (GRPO) & 0.760 & 22.72 & 8.06 & 49.90 & 4.02 & 1.034 & 16.63 & 2.61 & 62.96 & 1.65 \\
        $\pi_0$ (GRPO) & 0.640 & 21.51 & 10.56 & 65.11 & 6.88 & 0.829 & \textbf{12.95} & 9.00 & \underline{81.72} & 7.36 \\
        \bottomrule
    \end{tabular}
\end{table*}

\textbf{Reinforcement learning.}
Each request is associated with a set of geometrically valid candidate poses, motivating us to investigate whether rewards defined over this set can directly guide pose learning. Starting from SFT checkpoints, we apply GRPO~\cite{shao2024deepseekGRPO} to VLMs~\cite{bai2025qwen3vl,cai2025scaling,qwen35unify} and VLAs~\cite{shukor2025smolvla,BlackK_RSS_25pi0} using rewards based on positional and angular proximity to valid poses; implementation details are provided in the appendix. As shown in Table~\ref{tab:trained_rl_results}, fine-tuned Qwen3.5-4B achieves the highest overall success among the tested RL models, reaching 31.69\% on relative and 26.14\% on intrinsic requests. 

However, improvements over SFT are not consistent: fine-tuned $\pi_0$ improve on intrinsic requests but decline on relative requests and fine-tuned Qwen3-VL-2B loses accuracy on both. These results demonstrate the potential of geometric-reward optimization, while showing that its benefits vary across models and side conventions.

% Single-column alternatives for alternate layout comparison
\begin{figure}[!htbp]
    \centering
    \includegraphics[width=0.95\columnwidth]{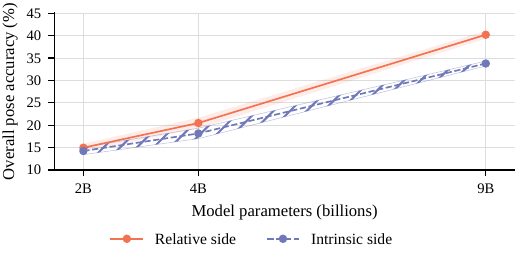}
    \caption{Model scaling. Solid/dashed: relative/intrinsic accuracy.}
    \label{fig:experimental_parameter_scaling}
    \vspace{-1em}
\end{figure}

\begin{figure}[!htbp]
    \centering
    \includegraphics[width=0.95\columnwidth]{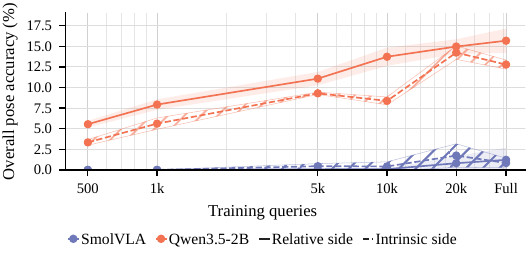}
    \caption{Dataset scaling. Solid/dashed: relative/intrinsic accuracy.}
    \label{fig:dataset_scaling}
\end{figure}

\begin{figure*}[!ht]
    \centering
    \includegraphics[width=0.96\textwidth]{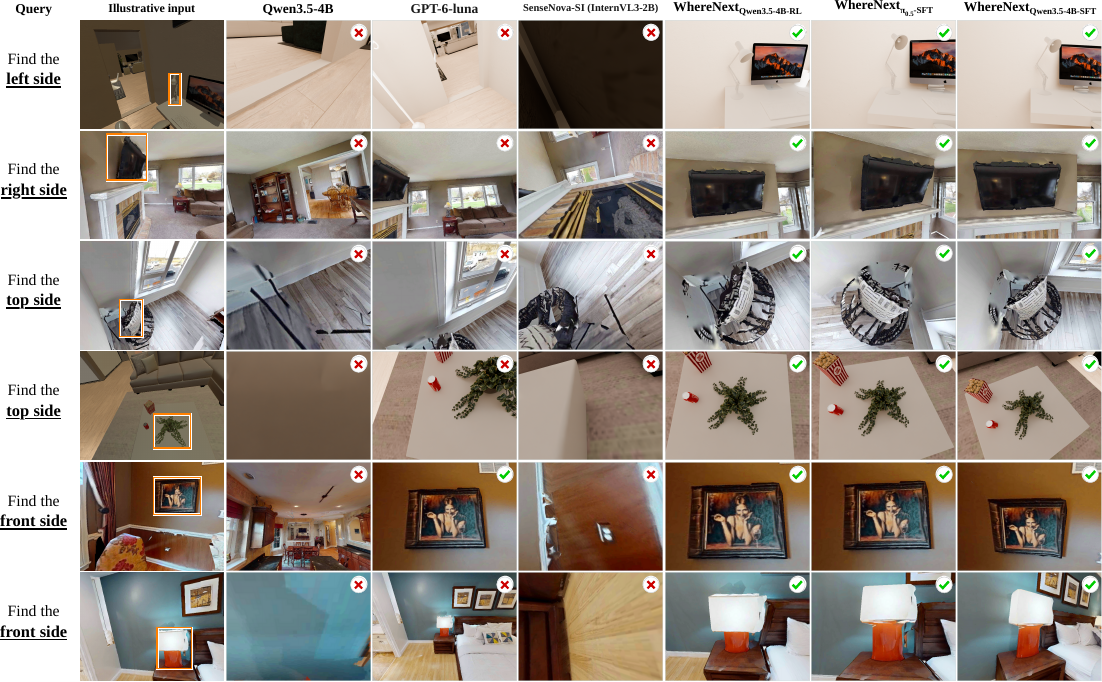}
    \caption{Rendered relative-side predictions; inputs mark targets. Checks/crosses indicate success/failure. 
    % Header checkpoint budgets differ from the quantitative table.
    }
    \label{fig:qualitative_relative_views}
\end{figure*}

\begin{figure}[ht]
    \centering
    \includegraphics[width=\columnwidth]{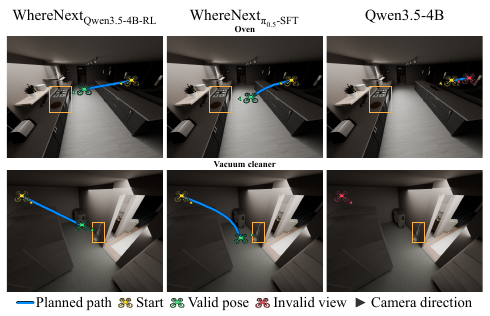}
    \caption{Planned paths to view an oven and vacuum cleaner. Columns compare Qwen3.5-4B RL, $\pi_{0.5}$ SFT, and base Qwen3.5-4B; orange boxes mark targets.}
    \label{fig:qualitative_planned_paths}
\end{figure}

\subsection{Model and Data Scaling}
We examine how model capacity and training set size affect viewpoint prediction. Under matched SFT budgets, larger Qwen3.5~\cite{qwen35unify} models consistently achieve higher overall pose accuracy under both side conventions (Fig.~\ref{fig:experimental_parameter_scaling}), supporting the benefit of increased capacity within the range.

The gains from additional training data vary across models (Fig.~\ref{fig:dataset_scaling}). Qwen3.5-2B~\cite{qwen35unify} improves steadily on relative requests, while intrinsic accuracy improves overall but fluctuates, peaking at 20k queries. SmolVLA~\cite{shukor2025smolvla}, however, remains near zero across the tested dataset sizes. These results demonstrate the value of additional supervision for receptive models, while showing that more data alone does not ensure effective adaptation.

\begin{table}[t]
    \centering
    \small
    \setlength{\tabcolsep}{2pt}
    \renewcommand{\arraystretch}{1.1}
    \caption{Our trained direct predictors versus pretrained agentic pipelines~\cite{wangPlanningViews2026} with different base-models. Values report overall accuracy (\%). Bold marks higher accuracy within each model pair.}
    \label{tab:agentic_comparison}
    \resizebox{0.99\columnwidth}{!}{%
    \begin{tabular}{lccrrrr}
        \toprule
        Model & Relative (\%)$\uparrow$ & Intrinsic (\%)$\uparrow$ & Token In$\downarrow$ & Token Out$\downarrow$ & TFLOPs$\downarrow$ & Turns$\downarrow$ \\
        \midrule
        \multicolumn{7}{l}{\textit{Agentic}} \\
        Gemma 3-4B & 0.00 & 0.67 & 3,192.93 & 372.72 & 78.25 & 4.93   \\
        Molmo2-4B & 0.67 & 0.00 & 15,573.65 & 765.78 & 261.75 & 9.75   \\
        Qwen3.5-4B & 5.33 & 1.33 & 5,630.41 & 800.02 & 64.61 & 7.99   \\
        Qwen3-VL-4B & 2.00 & 4.67 & 5,081.65 & 672.26 & 67.55 & 7.20   \\
        Spatial-SSRL-4B & 1.33 & 0.00 & 5,391.65 & 564.49 & 70.23 & 7.68   \\
        GPT-6 Luna & 17.33 & 8.67 & 5,490.36 & 525.60 & \textemdash & 6.68   \\
        \midrule
        \multicolumn{7}{l}{\textit{Ours}} \\
        \ours$_{Gemma 3-4B}$ & 12.00 & 8.67 & \textbf{905.57} & 95.23 & \underline{17.61} & \textbf{1}    \\
        \ours$_{Qwen3.5-4B}$ & \underline{18.00} & \underline{20.00} & \underline{982.67} & \underline{90.72} & \textbf{9.70} & \textbf{1}    \\
        \ours$_{Molmo2-4B}$ & \textbf{38.67} & \textbf{32.67} & 1,875.67 & \textbf{83.04} & 21.80 & \textbf{1}    \\
        \bottomrule
    \end{tabular}
    }
\end{table}
\subsection{\ours Training vs. Agentic Inference}
We compare our trained single-step predictors with an adaptation of ViewSuite's agentic pipeline~\cite{wangPlanningViews2026} using different pretrained backbones. All methods are evaluated on the same representative 150-object subset under both side conventions. Subset construction and implementation details are provided in the supplementary material.

Table~\ref{tab:agentic_comparison} reports average accuracy on relative-side queries, together with per-query input/output tokens, estimated FLOPs, and interaction turns. Trained direct predictors outperform agentic inference with the corresponding pretrained backbones while requiring fewer tokens, lower estimated FLOPs, and only one inference turn. These results highlight the value of dedicated pose learning, even when pretrained agentic pipelines have access to additional views.

% \begin{figure*}[!ht]
%     \centering
%     \includegraphics[width=0.96\textwidth]{figures/qualitative_relative_views.pdf}
%     \caption{Rendered relative-side predictions; inputs mark targets. Checks/crosses indicate success/failure. 
%     % Header checkpoint budgets differ from the quantitative table.
%     }
%     \label{fig:qualitative_relative_views}
% \end{figure*}

% \begin{figure}[ht]
%     \centering
%     \includegraphics[width=\columnwidth]{figures/qualitative_planned_paths.pdf}
%     \caption{Planned paths to view an oven and vacuum cleaner. Columns compare Qwen3.5-4B RL, $\pi_{0.5}$ SFT, and base Qwen3.5-4B; orange boxes mark targets.}
%     \label{fig:qualitative_planned_paths}
% \end{figure}

\subsection{Qualitative Analysis and Applications}
Figure~\ref{fig:qualitative_relative_views} visualizes the observations obtained from predicted poses. In these examples, pretrained models often lose the target, produce tilted views, or fail to frame the requested surface. Task-trained VLMs and VLAs instead produce valid views with different positions and orientations, illustrating both the benefits of dedicated learning and the existence of multiple valid solutions.

To demonstrate how predicted poses support autonomous observation, we integrate the predictor with trajectory planning in simulation (Fig.~\ref{fig:qualitative_planned_paths}). The predicted pose bridges semantic observation requirements and autonomous motion, providing a concrete spatial target for the planner to reach. This illustrates how observation pose prediction can serve as a component of autonomous perception systems. The supplementary video shows the resulting trajectories and onboard observations.

\section{Conclusion}\label{sec:conclude}
We formulate Question-Guided 6-DoF Viewpoint Prediction: from a single RGB-D view and an observation request, models must jointly predict camera position and orientation to reveal the specified object side while satisfying framing, visibility, and clearance constraints. We introduce \ours, a benchmark and training dataset with geometrically verified pose sets that accommodate multiple valid solutions. Evaluations across VLMs, VLAs, and learning regimes reveal substantial capability gaps and uneven gains from adaptation. Trained direct predictors outperform their pretrained agentic counterparts at lower inference cost, highlighting the value of dedicated learning while leaving reliable observation pose prediction an open challenge.

Limitation \& Future Work. Our task assumes explicit target objects and observation requirements. Future work could combine high-level reasoning, pose prediction, and motion planning to address more semantically complex questions, jointly determining what to inspect and where and how to observe it.
\section{LLM Usage Statement}
We used ChatGPT and Claude Code to assist with editing and refining author-produced manuscript text, related work and citations, code and implementation, experimental procedures and analyses, figures, and dataset preparation and annotation. These tools were not used to develop research ideas, hypotheses, claims, or conclusions. We did not provide the full manuscript or major parts of it to an LLM provider for reviewer-style feedback.

The authors independently verified relevant literature and citations, reviewed and tested AI-assisted code, and manually reviewed and revised all AI-assisted experimental, visual, data-related, and textual content. The authors take full responsibility for all submitted content.

{
    \small
    \bibliographystyle{ieeenat_fullname}
    \bibliography{main}
}

% WARNING: do not forget to delete the supplementary pages from your submission 

\clearpage
\setcounter{page}{1}
\maketitlesupplementary

% \section{Rationale}
% \label{sec:rationale}
% % 
% Having the supplementary compiled together with the main paper means that:
% % 
% \begin{itemize}
% \item The supplementary can back-reference sections of the main paper, for example, we can refer to \cref{sec:intro};
% \item The main paper can forward reference sub-sections within the supplementary explicitly (e.g. referring to a particular experiment); 
% \item When submitted to arXiv, the supplementary will already included at the end of the paper.
% \end{itemize}
% % 
% To split the supplementary pages from the main paper, you can use \href{https://support.apple.com/en-ca/guide/preview/prvw11793/mac#:~:text=Delete%20a%20page%20from%20a,or%20choose%20Edit%20%3E%20Delete).}{Preview (on macOS)}, \href{https://www.adobe.com/acrobat/how-to/delete-pages-from-pdf.html#:~:text=Choose%20%E2%80%9CTools%E2%80%9D%20%3E%20%E2%80%9COrganize,or%20pages%20from%20the%20file.}{Adobe Acrobat} (on all OSs), as well as \href{https://superuser.com/questions/517986/is-it-possible-to-delete-some-pages-of-a-pdf-document}{command line tools}.

\section{Viewpoint Generation}
\label{sec:suppl_viewpoints}

\subsection{Side Definitions}
\label{sec:suppnew_suppl_methodology_sides}
The initial camera view determines the viewer-relative front. Front is the camera-facing vertical oriented bounding box (OBB) face with the largest image-clipped projected area, back is opposite, and left/right follow the viewer facing front. Top and bottom are oriented following gravity.

For intrinsic queries, we first locate the object's own front. We use OrientAnythingV2~\cite{wang2026orient} to estimate the intrinsic front from 3--5 views. Symmetry orders $\alpha\in\{1,2,4\}$ expand directions by $360^{\circ}j/\alpha$; full rotational symmetry abstains. Rays from the OBB centre assign directions to faces, favouring larger faces at edges and abstaining on equal-area ties. Each image votes at most once per face. Acceptance requires a unique winner with at least two votes, followed by manual exclusions.

\begin{figure}[t]
    \centering
    \includegraphics[width=\columnwidth]{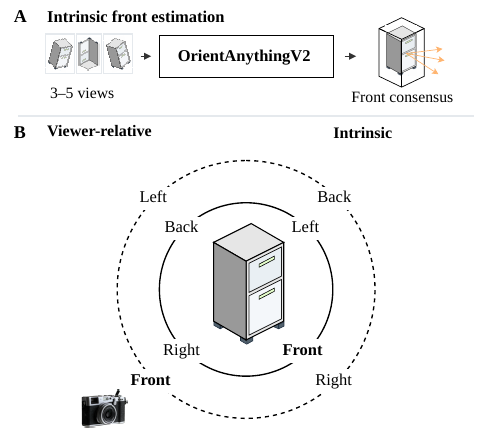}
    \caption{(A) Identifying intrinsic-fronts. (B) Viewer-relative (dotted lines) and intrinsic (solid lines) sides.}
    \label{fig:suppnew_suppl_intrinsic_side_conventions}
\end{figure}

Once we accept an intrinsic front, we relabel the ten directions on the same viewpoint samples. Top/bottom remain gravity-aligned, while intrinsic left/right follow the object's perspective. Figure~\ref{fig:suppnew_suppl_intrinsic_side_conventions} illustrates both conventions.

\subsection{What Makes a Valid Viewpoint?}
\label{sec:suppnew_suppl_methodology_viewpoint_finding}

To sample candidate poses, we extend a viewing line from the OBB centre along its front normal and aim the camera back at the centre. At distance $r$, we project the eight corners and measure the larger of the horizontal and vertical spans, each relative to the corresponding image dimension.
\begin{equation}
 s(r)=\max\!\left(\frac{u_{\max}-u_{\min}}{W},
                       \frac{v_{\max}-v_{\min}}{H}\right).
\end{equation}

The near limit corresponds to 100\% span and the far limit to 50\%. We sample the viewing line in 0.1\,m steps between these limits, including both endpoints. We then rotate the line about the object centre in $10^{\circ}$ steps in azimuth and elevation, reusing the same distances in every direction.

Each candidate camera pose must satisfy four conditions.
\begin{enumerate}
    \item The projected object bounding box must fit entirely within the image and span 50--100\% along its larger dimension relative to the image width or height.
    \item External geometry may occlude at most 15\% of the object.
    \item The view must contain more than 200 visible target pixels.
    \item The camera must lie within the 3D scene bounds and cannot intersect with other objects.
\end{enumerate}

To measure external occlusion, we cast rays through the target's projected footprint. For ray $j$, let $d_T(j)$ and $d_E(j)$ be the distances to the first intersections with the target and external geometry, respectively. The occlusion fraction is
\begin{equation}
 \begin{aligned}
 \mathcal S&=\{j\mid d_T(j)<\infty\},\qquad \delta=0.02\,\mathrm m,\\
 o&=\frac{\sum_{j\in\mathcal S}
          \mathbf1[d_E(j)<d_T(j)-\delta]}{|\mathcal S|}.
 \end{aligned}
\end{equation}

\subsubsection{Assigning Views to Sides}
\label{sec:supp_sector_assignment}
Let $\mathbf u$ be the unit direction from the object centre to a candidate camera in the object frame. The eight horizontal normals are
\begin{equation}
 \mathbf n_k=(\sin(k\pi/4),0,\cos(k\pi/4))^{\top},\quad k=0,\ldots,7,
\end{equation}
ordered front, front-right, right, back-right, back, back-left, left, and front-left. Top/bottom add $(0,\pm1,0)^{\top}$. We assign each sample to the normal that maximizes $\mathbf n^{\top}\mathbf u$, giving horizontal sectors of $\pm22.5^{\circ}$ around their normals.
A side is usable if at least 30\% of its sampled views are valid.

Front, back, left, and right queries accept their sector and its two adjacent diagonals. Top and bottom accept only their own sectors.

\subsection{Selecting the Initial Camera View}
\label{sec:supp_initial_view}

The initial view is the observation from which the model predicts its next pose. We sample 48 azimuths across up to three image-span intervals. We target views in which the object spans 5--50\% of the image and the camera is 1--2\,m above the floor. We rank candidates by occlusion and by how much of the object is uniquely visible from each view.

A random rotation is applied to the highest-ranked view to move the object off-centre while keeping it fully in frame. If no sampled rotation meets this condition, the centred view is kept.

We classify initial views with multiple instances of the target category as \emph{hard} and those with a single instance as \emph{easy}. WhereNext includes only easy views.

\subsection{Determining Ideal Views}
\label{sec:suppnew_suppl_methodology_ideal_views}

A usable side can have many valid viewpoints. To select one supervision target, we use connected patches to find a pose near the side axis, then refine it towards the object.

First, neighbouring angular and radial samples are grouped into patches within the requested sector. A patch qualifies with at least 12 views across three directions and two radii, or one radius if only one was sampled. Its representative is the measured view nearest its centroid. We choose the representative best aligned with the side normal. If none qualify, we choose the valid view nearest to the side centre at the midpoint radius.

If there are multiple ideal valid views within 0.15\,m of the side-axis, we select the view closest to the OBB surface. We express the selected pose relative to the initial camera for SFT.

\section{WhereNext Dataset}
\label{sec:suppnew_suppl_methodology_dataset}

We construct RGB-D examples with Habitat-Sim~\cite{savva2019habitat} from ScanNet~\cite{dai2017scannet}, HM3D~\cite{ramakrishnan2021habitatmatterport,yadav2023habitatmatterport}, MP3D~\cite{chang2017matterport3d}, HSSD~\cite{khanna2023habitat}, Replica~\cite{straub2019replica}, and 3RScan~\cite{wald2019rio}. Each query records the RGB-D observation, camera intrinsics and initial pose, a target description, and its valid viewpoints.

We exclude structural, unknown, unlabeled, and nonspecific categories such as numbered objects. Qwen3-VL-8B-Instruct~\cite{bai2025qwen3vl} then screens individual instances. We retain instances with meaningful sides and its visible scan is of good quality.

GPT-6 Luna performs a second review on test examples at maximum reasoning effort. We retain examples with a clear description, meaningful sides, and good visible scan quality. Sec.~\ref{sec:suppl_visual_filtering_prompts} gives the prompts for both screening stages.

\subsection{Visual Filtering Prompts}
\label{sec:suppl_visual_filtering_prompts}
Both screening prompts receive the initial RGB image and the target category and description. Full dataset filtering screens the entire dataset and test set filtering is a second filter that is applied after the full dataset filtering.

\paragraph{Full dataset filtering}
\begin{quote}
\small\raggedright
Visually assess the target in this initial RGB image.
Category: \{category\}
Target description: \{description\}
Make two independent judgments:

1. Viewpoint exclusion (yes/no): yes if the target is either: spherical/cylindrical, rotationally symmetric, has no clear sides, has no distinct front or back, or the target visually appears to be featureless. Examples
include a round bottle, an irregular plant without a stable front, a door frame,
or an undifferentiated panel. Decide from appearance and category.
Use no if it is a coherent object with visually meaningful sides.
If the target/image is uninterpretable, use yes.

2. Scan quality (good/bad/uncertain/uninterpretable): good if identifiable and sufficiently visible with no major defects; bad for targets with substantially missing surfaces, holes, fragments, distortion, fused geometry, or texture corruption; uncertain if the target is interpretable but a possible defect cannot be distinguished from normal shape/occlusion; uninterpretable if the image/target cannot be interpreted or uniquely identified, including severe
blur, darkness, insufficient visible detail, or severe occlusion.
Ignore clutter, normal wear, minor blemishes and lack of photorealism.
Viewpoint exclusion and scan quality are independent judgements, neither should influence the judgement of the other.

Reply with exactly two lowercase labels separated by one space:
yes or no, then good or bad or uncertain or uninterpretable.
Example format: no good

No JSON, explanation, punctuation or additional text.
\end{quote}

\paragraph{Test set filtering}
\begin{quote}
\small\raggedright
Assess whether this target is suitable for a dataset of front/side/back
viewpoint questions.

You receive one initial RGB image, a target category, and a target
description. Judge only what this image supports.

Category: \{category\}
Target description: \{description\}

Make three separate judgments:

1. TARGET IDENTITY: clear / ambiguous / not\_identifiable

clear:
The description and image identify one specific visible target.
Multiple objects of the same category are acceptable only if the
description uniquely distinguishes the intended one.

ambiguous:
Two or more visible objects plausibly match the description, and
you cannot confidently determine which is intended.

not\_identifiable:
No matching target can be confidently identified because it is
absent, too small, too dark, too blurred, or too heavily occluded.
Do not substitute another object for the intended target.

2. VIEWPOINT SUITABILITY: suitable / unsuitable / uncertain

suitable:
The identified target is a coherent object with meaningful,
distinguishable front/side/back views.

unsuitable:
Its visible shape is spherical, rotationally symmetric, featureless,
or otherwise lacks meaningful distinguishable sides. Also exclude
empty openings, door frames, undifferentiated surfaces, and structural
fragments that do not form a coherent viewpoint target.

Judge the actual instance. A circular feature does not make the
whole object unsuitable: a washing machine can have a round door
while still having a clear front and sides. Handles, controls,
backrests, and other structural features can distinguish sides.

Do not reject an object simply because only one side is visible.
Do not infer symmetry solely from its category.
If the target is not uniquely identifiable, use uncertain.
If the target is identifiable but the evidence is insufficient to
judge viewpoint suitability, use uncertain.

In this dataset, FRONT is the object face occupying the largest
visible area initially. Assess whether different views are meaningful;
do not require a conventional semantic front.

3. VISIBLE SCAN QUALITY: good / bad / uncertain / unassessable

good:
The target is sufficiently visible and its visible reconstruction
is intact enough to support a meaningful viewpoint judgment.

bad:
The target has clear, substantial reconstruction defects, such as
missing surfaces, holes, floating fragments, collapsed or fused
geometry, severe distortion, or severe texture corruption.

uncertain:
The target is identifiable, but a possible substantial defect cannot
be distinguished from normal shape, material, or ordinary occlusion.

unassessable:
The target is not uniquely identifiable or too little is visible
to assess its reconstruction.

Judge defects on the target itself. Ignore background damage,
ordinary clutter, normal wear, minor blemishes, and synthetic or
non-photorealistic rendering. Ordinary occlusion is not a scan defect.
Do not claim that unseen surfaces are intact.

Return only this JSON, replacing the illustrative values with your judgments:
\{
  "target\_identity": "clear",
  "viewpoint\_suitability": "suitable",
  "scan\_quality": "good",
  "reason": "One short sentence citing the decisive visible evidence."
\}

\end{quote}

\subsection{Dataset Statistics}
\label{sec:suppl_statistics}
Each query targets one usable side. WhereNext contains 28,010 objects (23,684 train and 4,326 test) and 48,541 queries (41,023 train and 7,518 test), of which 43,082 are relative and 5,459 are intrinsic. Table~\ref{tab:suppnew_experimental_query_sources} breaks down intrinsic objects and queries by source and split. Tables~\ref{tab:supp_usable_test_breakdown} and~\ref{tab:supp_usable_train_breakdown} count objects and scenes with at least one usable query.

\begin{table}[t]
    \centering
    \footnotesize
    \setlength{\tabcolsep}{2pt}
    \captionsetup{justification=centering}
\caption{WhereNext intrinsic subset breakdown.}
    \label{tab:suppnew_experimental_query_sources}
    \begin{tabular}{@{}lrrrrrr@{}}
        \toprule
        & \multicolumn{3}{c}{Objects} & \multicolumn{3}{c}{Queries} \\
        \cmidrule(lr){2-4}\cmidrule(lr){5-7}
        Source & Train & Test & All & Train & Test & All \\
        \midrule
        HM3D~\cite{ramakrishnan2021habitatmatterport,yadav2023habitatmatterport} & 832 & 137 & 969 & 1,450 & 245 & 1,695 \\
        HSSD~\cite{khanna2023habitat} & 1,022 & 347 & 1,369 & 1,956 & 657 & 2,613 \\
        MP3D~\cite{chang2017matterport3d} & 302 & 39 & 341 & 588 & 65 & 653 \\
        ScanNet~\cite{dai2017scannet} & 148 & 24 & 172 & 258 & 39 & 297 \\
        Replica~\cite{straub2019replica} & 8 & 4 & 12 & 12 & 7 & 19 \\
        3RScan~\cite{wald2019rio} & 99 & 15 & 114 & 162 & 20 & 182 \\
        \midrule
        \textbf{Total} & \textbf{2,411} & \textbf{566} & \textbf{2,977} & \textbf{4,426} & \textbf{1,033} & \textbf{5,459} \\
        \bottomrule
    \end{tabular}
\end{table}

\begin{table}[!htbp]
    \centering
    \footnotesize
    \setlength{\tabcolsep}{2pt}
    \captionsetup{justification=centering}
\caption{WhereNext query counts breakdown.}
    \label{tab:suppnew_experimental_intrinsic_side_distribution}
    \begin{tabular}{@{}lrrrrrr@{}}
        \toprule
        & \multicolumn{3}{c}{Relative side} & \multicolumn{3}{c}{Intrinsic side} \\
        \cmidrule(lr){2-4}\cmidrule(lr){5-7}
        Side & Train & Test & All & Train & Test & All \\
        \midrule
        Front & 17,341 & 3,280 & 20,621 & 1,418 & 346 & 1,764 \\
        Back & 1,702 & 239 & 1,941 & 469 & 98 & 567 \\
        Left & 3,210 & 508 & 3,718 & 504 & 116 & 620 \\
        Right & 4,268 & 690 & 4,958 & 502 & 110 & 612 \\
        Top & 8,779 & 1,592 & 10,371 & 1,521 & 356 & 1,877 \\
        Bottom & 1,297 & 176 & 1,473 & 12 & 7 & 19 \\
        \midrule
        \textbf{Total} & \textbf{36,597} & \textbf{6,485} & \textbf{43,082} & \textbf{4,426} & \textbf{1,033} & \textbf{5,459} \\
        \bottomrule
    \end{tabular}
\end{table}

\begin{table}[t]
    \centering\scriptsize
    \setlength{\tabcolsep}{3pt}
    \captionsetup{justification=centering}
    \caption{WhereNext train set breakdown by source.}
    \label{tab:supp_usable_train_breakdown}
    \begin{tabular}{@{}lrrrr@{}}
        \toprule
        Source & Scenes & Objects & Categories & Queries \\
        \midrule
        \multicolumn{5}{@{}l}{\textit{Relative side}} \\
            HM3D & 145 & 11,098 & 829 & 17,255 \\
            HSSD & 124 & 6,895 & 330 & 12,219 \\
            MP3D & 60 & 2,719 & 33 & 4,451 \\
            ScanNet & 413 & 676 & 32 & 1,080 \\
            Replica & 8 & 79 & 35 & 138 \\
            3RScan & 380 & 917 & 144 & 1,454 \\
        \midrule
        \textbf{Total} & \textbf{1,130} & \textbf{22,384} & \textbf{944} & \textbf{36,597} \\
        \midrule
        \multicolumn{5}{@{}l}{\textit{Intrinsic side}} \\
            HM3D & 142 & 796 & 103 & 1,450 \\
            HSSD & 124 & 977 & 109 & 1,956 \\
            MP3D & 56 & 295 & 20 & 588 \\
            ScanNet & 128 & 143 & 11 & 258 \\
            Replica & 4 & 7 & 5 & 12 \\
            3RScan & 78 & 86 & 21 & 162 \\
        \midrule
        \textbf{Total} & \textbf{532} & \textbf{2,304} & \textbf{184} & \textbf{4,426} \\
        \bottomrule
    \end{tabular}
\end{table}

\begin{table}[t]
    \centering\scriptsize
    \setlength{\tabcolsep}{3pt}
    \captionsetup{justification=centering}
    \caption{WhereNext test set breakdown by source.}
    \label{tab:supp_usable_test_breakdown}
    \begin{tabular}{@{}lrrrr@{}}
        \toprule
        Source & Scenes & Objects & Categories & Queries \\
        \midrule
        \multicolumn{5}{@{}l}{\textit{Relative side}} \\
            HM3D & 36 & 1,707 & 336 & 2,601 \\
            HSSD & 43 & 1,842 & 211 & 3,065 \\
            MP3D & 11 & 299 & 28 & 452 \\
            ScanNet & 79 & 114 & 23 & 180 \\
            Replica & 8 & 38 & 19 & 56 \\
            3RScan & 45 & 89 & 44 & 131 \\
        \midrule
        \textbf{Total} & \textbf{222} & \textbf{4,089} & \textbf{446} & \textbf{6,485} \\
        \midrule
        \multicolumn{5}{@{}l}{\textit{Intrinsic side}} \\
            HM3D & 36 & 135 & 34 & 245 \\
            HSSD & 42 & 340 & 65 & 657 \\
            MP3D & 8 & 38 & 7 & 65 \\
            ScanNet & 21 & 23 & 6 & 39 \\
            Replica & 2 & 4 & 1 & 7 \\
            3RScan & 13 & 15 & 7 & 20 \\
        \midrule
        \textbf{Total} & \textbf{122} & \textbf{555} & \textbf{94} & \textbf{1,033} \\
        \bottomrule
    \end{tabular}
\end{table}

\subsection{WhereNext Intrinsic Subset}
\label{sec:suppnew_experimental_intrinsic_subset}
\begin{figure*}[t]
    \centering
    \begin{minipage}[t]{0.49\textwidth}
        \centering
        \includegraphics[width=\linewidth]{figures/full_dataset_wordmap.pdf}
        \par\small (a) Full dataset.\\ 28,010 objects; 1,143 categories.
    \end{minipage}\hfill
    \begin{minipage}[t]{0.49\textwidth}
        \centering
        \includegraphics[width=\linewidth]{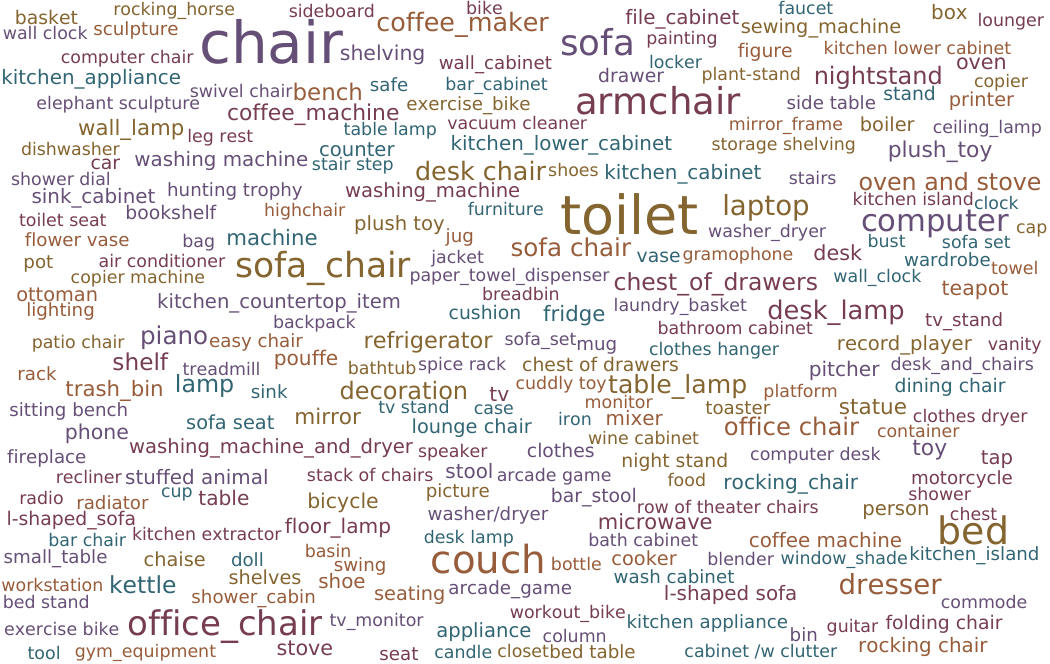}
        \par\small (b) Intrinsic-side subset.\\ 2,977 objects; 228 categories.
    \end{minipage}
    \caption{Object category frequencies in the full dataset and intrinsic subset.}
    \label{fig:suppnew_experimental_dataset_wordmaps}
\end{figure*}

The intrinsic subset covers 2,977 objects (10.6\% of all objects), including 2,411 train and 566 test. It spans 228 of the dataset's 1,143 source categories. Wordmaps are shown in Fig.~\ref{fig:suppnew_experimental_dataset_wordmaps} to illustrate the distribution of objects across categories. The intrinsic subset contributes 4,426 train and 1,033 test queries. Front annotation follows Sec.~\ref{sec:suppnew_suppl_methodology_sides}.

\subsection{Agentic Evaluation Subset}
\label{sec:suppl_agentic_subset}
To compare the two front conventions from the same initial observation, we randomly sample 150 test objects across the relative and intrinsic subset. The agentic evaluation subset contains 53 HSSD, 52 HM3D, 28 MP3D, 11 ScanNet, 5 3RScan, and 1 Replica object. Section~\ref{sec:suppl_agentic_integration} describes how the agent processes each query.
\section{Training and Implementation Details}
\label{sec:suppl_training}

\subsection{Models and Initialization}
\label{sec:suppnew_experimental_baseline_inference}
We initialize from the released baselines in Tab.~\ref{tab:suppnew_sft_hyperparameters}, including Qwen3.5~\cite{qwen35unify}, Qwen3-VL-Instruct~\cite{bai2025qwen3vl}, SenseNova-SI-InternVL3~\cite{cai2025scaling}, Spatial-SSRL~\cite{liu2025spatialssrl}, SmolVLM2-Instruct~\cite{marafioti2025smolvlm}, Gemma~3-IT~\cite{team2025gemma}, and Molmo2~\cite{clark2026molmo2}. For VLAs, we use the pretrained checkpoints released by the authors of SmolVLA~\cite{shukor2025smolvla}, $\pi_0$~\cite{BlackK_RSS_25pi0}, $\pi_{0.5}$~\cite{pi_05_black}, MolmoAct2~\cite{fang2026molmoact2}, and OpenVLA~\cite{kim2025openvla}.

For baseline inference, we run open models in BF16 and GPT-6 Luna~\cite{openai2026gpt6luna} at low reasoning effort.

\subsection{Adapting Native Action Interfaces}
\label{sec:supp_action_interfaces}
We adapt pretrained VLA policies to predict a single camera pose. The task requires one six-dimensional camera action,
\begin{equation}
 \mathbf a=(t_x,t_y,t_z,r_x,r_y,r_z),
\end{equation}
with translations in metres and rotations in degrees. We provide RGB and depth separately to preserve both appearance and geometric cues. As the observation contains no robot state, we supply a fixed neutral state to the native interfaces. SmolVLA and MolmoAct2 retain their native action experts and projections. For the $\pi_0$ family, we pad each action to match the expected 32-dimensional input and decode only the first six coordinates.

Translation and rotation have different units and ranges. We scale each coordinate using its first and 99th percentiles in the training set, $q_{.01}$ and $q_{.99}$,
\begin{equation}
 \widetilde a_j=2\frac{a_j-q_{.01,j}}
 {q_{.99,j}-q_{.01,j}+\varepsilon}-1.
\end{equation}
SmolVLA and MolmoAct2 clip the normalized coordinates to $[-1,1]$. The $\pi_0$ family uses unclipped quantile normalization with $\varepsilon=10^{-6}$. At inference, we invert the scaling to recover translations in metres and rotations in degrees.

OpenVLA uses a token-based action interface. We encode the six normalized camera coordinates as action tokens and add a dummy seventh coordinate to match the native action format. The seventh coordinate is discarded when decoding the pose. 

\subsection{Image and Instruction Processing}
\label{sec:suppl_input_processing}
We tokenize the task instruction with each model's native tokenizer. For RGB-D models, we pass the aligned RGB image and visualized depth map as separate $640\times480$ images to the model's preprocessing pipeline.

\textbf{VLAs.} The preprocessing pipelines for SmolVLA, $\pi_0$, $\pi_{0.5}$, MolmoAct2, and OpenVLA are used to resize both RGB and depth to $224\times224$ pixels.

\textbf{VLMs.} The preprocessors for Qwen3.5, Qwen3-VL-Instruct, and Spatial-SSRL-Qwen3VL-4B support dynamic image resolution. SenseNova-SI-InternVL3 and SmolVLM2-Instruct preprocess images into $448\times448$ and $384\times384$ tiles, respectively. Gemma~3-IT's preprocessor produces $896\times896$ images, and Molmo2-4B's preprocessor produces $378\times378$ crops.

\subsection{Parsing Model Outputs}
\label{sec:suppl_output_validation}
We decode VLA poses directly from the predicted actions. For VLMs, the pose is extracted from a response block enclosed in \texttt{<answer>} and \texttt{</answer>} tags. The following example shows the fields for a reachable pose.
\begin{verbatim}
<answer>
decision: reachable
translation_m: [0.25, 0.0, 0.5]
rotation_deg: [-5.0, -15.0, 0.0]
confidence: 0.8
</answer>
\end{verbatim}
Reachable responses must provide three finite translation values in metres, three finite rotation values in degrees, and a scalar confidence in $[0,1]$. Unreachable responses include only the decision and confidence fields. Responses that fail these format checks count as evaluation failures.

\subsection{Agentic Inference Integration}
\label{sec:suppl_agentic_integration}
For each request, we run ViewAgent's implementation~\cite{wangPlanningViews2026} with Habitat and the model endpoints. At each turn, the model uses the RGB-D and action history to propose a move, stop, or declare the requested view unreachable. Each move supplies a new observation. The episode allows up to ten moves and ends with a final assessment. The prompts are provided in Sec.~\ref{sec:suppl_agentic_prompts}.

\subsection{Supervised Fine-Tuning}
\label{sec:supp_supervised_objectives}
VLMs and VLAs are finetuned on 36,597 RGB-D queries for 10,000 optimizer updates with a batch size of 32, using the ideal views selected in Sec.~\ref{sec:suppnew_suppl_methodology_ideal_views} as pose targets. For VLMs, we freeze the vision encoder and connector and train the language decoder. Given the images, instruction, and ground-truth answer prefix, the decoder learns to predict the next token in the reference answer. We compute the loss on the reference answer as
\begin{equation}
 \mathcal L_{\mathrm{SFT}}=-\sum_{t\in\mathcal A}
 \log p_{\theta}(y_t\mid I,D,x,y_{<t}),
\end{equation}
where $\mathcal A$ indexes the answer tokens. We use AdamW with $\beta_1=0.9$, $\beta_2=0.95$, and $\epsilon=10^{-8}$, with gradient-norm clipping at 1.0 and BF16 computation.

For VLAs, we freeze the encoders and train the action prediction components. OpenVLA learns to predict discrete action tokens, while continuous-action VLAs use their flow-matching losses to predict normalized camera actions. We follow each model's native training recipe with the settings listed in Tab.~\ref{tab:suppnew_sft_hyperparameters}.

\begin{table}[t]
    \centering\scriptsize
    \setlength{\tabcolsep}{2pt}
    \renewcommand{\arraystretch}{1.12}
    \captionsetup{justification=centering}
\caption{SFT hyperparameters with cosine learning-rate scheduling.}
    \label{tab:suppnew_sft_hyperparameters}
    \begin{tabular}{@{}lcrr@{}}
        \toprule
        Model & LR & Warmup steps & Decay \\
        \midrule
        Qwen3.5-2B / 4B / 9B & $10^{-5}$ & 0 & 0.1 \\
        Qwen3-VL-2B / 4B & $10^{-5}$ & 0 & 0.1 \\
        Spatial-SSRL-Qwen3VL-4B & $10^{-5}$ & 0 & 0.1 \\
        SenseNova-SI-InternVL3-2B & $10^{-5}$ & 0 & 0.1 \\
        SmolVLM2-2.2B & $10^{-5}$ & 0 & 0.1 \\
        Gemma 3-4B & $10^{-5}$ & 0 & 0.1 \\
        Molmo2-4B & $10^{-5}$ & 200 & 0 \\
        $\pi_0$ / $\pi_{0.5}$ & $2.5\times10^{-5}$ & 500 & $10^{-10}$ \\
        SmolVLA & $10^{-4}$ & 1,000 & $10^{-10}$ \\
        MolmoAct2 & $5\times10^{-5}$ & 200 & 0 \\
        OpenVLA-7B & $2\times10^{-5}$ & 0 & 0 \\
        \bottomrule
    \end{tabular}
\end{table}

\subsection{Reinforcement Learning}
\label{sec:supp_grpo_details}

\begin{table}[t]
    \centering\scriptsize
    \setlength{\tabcolsep}{2pt}
    \renewcommand{\arraystretch}{1.12}
    \captionsetup{justification=centering}
\caption{RL hyperparameters with cosine learning-rate scheduling.}
    \label{tab:suppnew_rl_hyperparameters}
    \begin{tabular}{@{}lcrr@{}}
        \toprule
        Recipe & LR & Decay & KL \\
        \midrule
        VLM GRPO & $10^{-5}$ & 0.1 & 0.04 \\
        Flow VLA GRPO & $5\times10^{-6}$ & 0.01 & 0 \\
        Token VLA GRPO & $5\times10^{-6}$ & 0.01 & 0 \\
        \bottomrule
    \end{tabular}
\end{table}

The VLM and VLA models are initialized from their SFT checkpoints. For each prediction, we select the valid training pose with the smallest positional distance, $i^*=\arg\min_i d_i$. We compute the geometric reward using the positional and angular errors relative to that same pose,
\begin{equation}
 r_{\mathrm{geo}}=\left(1+\sqrt{(d_{i^*}/0.1)^2+(\theta_{i^*}/18.435)^2}\right)^{-1},
\end{equation}
where $d_i$ (metres) and $\theta_i$ (degrees) are the positional and angular errors relative to valid training pose $i$. Invalid or unreachable responses receive zero geometric reward.

For VLMs, we also reward correct formatting. A complete, parseable, nontruncated \texttt{<answer>} block ending the response receives a 0.25 bonus. Otherwise, each correct component earns 0.025, covering opening/closing tags, decision, confidence, and two pose vectors. For $k$ correct components,
\begin{equation}
 r_{\mathrm{text}}=\begin{cases}
 0.25+r_{\mathrm{geo}},&\text{complete valid format},\\
 0.025k,&\text{otherwise, }k>0,\\
 -1,&k=0.
 \end{cases}
\end{equation}

We sample $G=8$ responses or actions per request with batch size 32. VLMs use $r_{\mathrm{text}}$, while both token-based and continuous-action VLAs use the geometric reward. We compare each reward with the other rewards in its group to obtain the advantage,
\begin{equation}
 A_i=\frac{r_i-\overline r}{\operatorname{std}(r_1,\ldots,r_G)+\varepsilon}.
\end{equation}
The clipped policy objective uses an importance ratio $\rho_i$ and clipping radius $\eta=0.2$,
\begin{equation}
 \mathcal L_{\mathrm{clip}}=-\mathbb E_i\!\left[
 \min\!\left(\rho_i A_i,
 \operatorname{clip}(\rho_i,1-\eta,1+\eta)A_i\right)\right].
\end{equation}
VLM GRPO samples at temperature 0.9 with a 512-token limit. AdamW settings follow SFT. Table~\ref{tab:suppnew_rl_hyperparameters} lists RL learning rates and KL coefficients.

For continuous-action VLAs, Flow-GRPO samples camera actions through Gaussian flow transitions with noise 0.5. It replays sampled transitions to compute likelihood ratios over the six camera coordinates, using two passes per rollout. For token-based VLA GRPO, OpenVLA samples six camera-action tokens at temperature 0.9 and fixes the seventh coordinate to zero. The six tokens are decoded into a camera pose for geometric scoring and the clipped policy objective is computed from their token-level likelihood ratios.

\section{Evaluation Protocol}
\label{sec:suppl_evaluation}

\subsection{Camera, Observations, and Pose Conversion}
\label{sec:suppnew_camera_suppl}
Each model receives an aligned RGB-D observation at $640\times480$ pixels with a $90^{\circ}$ horizontal field of view. We encode depth linearly from white at 0\,m to near-black at 10\,m. Values beyond 10\,m and invalid depths appear black.

The initial camera frame has its origin at the optical centre. Its $x$-axis points right in the image, its $y$-axis points up, and its $z$-axis points forward into the scene. Given the predicted translation $\mathbf t$ and rotation angles $(r_x,r_y,r_z)$ in this convention, we convert them to Habitat-Sim’s camera convention as follows.
\begin{equation}
 R_{\Delta}=R_z(-r_z)R_x(r_x)R_y(r_y),\qquad
 \mathbf t_c=(t_x,t_y,-t_z)^{\top}.
\end{equation}
Forward is $+z$ in the model output and $-z$ in Habitat-Sim, so we flip the signs of translation along that axis ($t_z$) and rotation about it ($r_z$).
The predicted camera-to-world transformation is
\begin{equation}
 T_{\mathrm{pred}}=T_{\mathrm{initial}}
 \begin{bmatrix}R_{\Delta}&R_{\Delta}\mathbf t_c\\\mathbf0^{\top}&1\end{bmatrix}.
\end{equation}
We first rotate the camera, then translate it along the rotated camera axes.

\subsection{Pose Scoring and Metrics}
\label{sec:supp_scoring_details}

For each easy test query, we parse the model's response and convert it to a camera pose. The requested side determines which sectors supply valid and invalid reference poses (Sec.~\ref{sec:supp_sector_assignment}).

Let $d_+$ and $d_-$ be the Euclidean distances in metres from the predicted position to the nearest valid and invalid reference poses, respectively. The predicted position passes when
\begin{equation}
    d_{+} \leq 0.10\,\mathrm{m}
    \quad\text{and}\quad
    d_{+} \leq d_{-}.
    \label{eq:suppnew_supplmethodology_position_success}
\end{equation}

If the position passes, the predicted orientation is compared with the orientation of the nearest valid pose. For their unit quaternions $\hat{\mathbf q}$ and $\mathbf q_{\mathrm{gt}}$, the absolute dot product is computed $s=|\hat{\mathbf q}^{\top}\mathbf q_{\mathrm{gt}}|$. The angular error in degrees is $(360/\pi)\arccos(s)$. It is at most $\tau_{\mathrm{deg}}=18.435^{\circ}$ when
\begin{equation}
    s \geq \cos\!\left(\frac{\pi\,\tau_{\mathrm{deg}}}{360}\right)
      \approx 0.987087.
    \label{eq:suppnew_supplmethodology_rotation_success}
\end{equation}

Equivalently, the angular error is the geodesic angle of $R_{\mathrm{ref}}^{\top}R_{\mathrm{pred}}$,
\begin{equation}
 e_r=\frac{180}{\pi}\arccos\!\left(
 \operatorname{clip}\!\left(\frac{\operatorname{tr}(R_{\mathrm{ref}}^{\top}R_{\mathrm{pred}})-1}{2},-1,1\right)\right).
\end{equation}

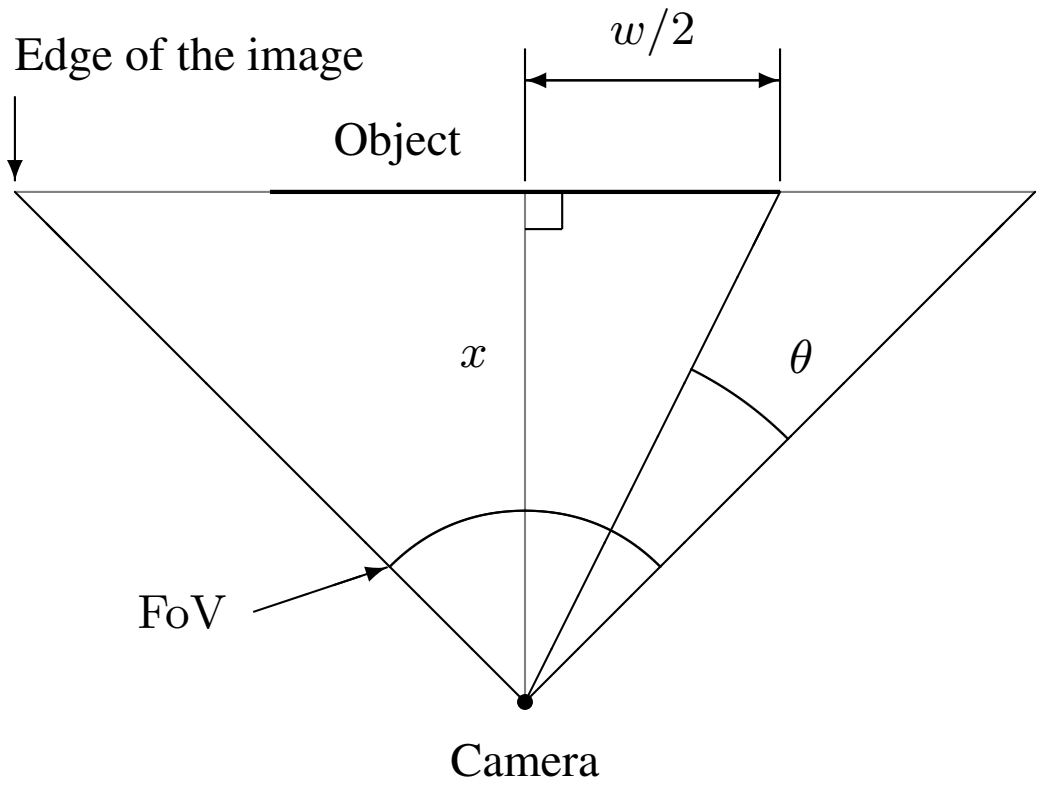
\begin{figure}[t]
 \centering
 \setlength{\unitlength}{1pt}
 \begin{picture}(224,152)
  {\color{gray}
   \put(16,114){\line(1,0){192}}
   \put(112,18){\line(0,1){96}}
  }
  \put(112,18){\line(-1,1){96}}
  \put(112,18){\line(1,1){96}}
  \put(112,18){\line(1,2){48}}
  \thicklines
  \put(64,114){\line(1,0){96}}
  \thinlines
  \put(112,107){\line(1,0){7}}
  \put(119,107){\line(0,1){7}}
  \put(112,18){\circle*{3}}
  \put(112,7){\makebox(0,0){\small Camera}}
  \put(16,139){\makebox(0,0)[l]{\small Edge of the image}}
  \put(16,132){\vector(0,-1){16}}
  \put(88,123){\makebox(0,0){\small Object}}
  \put(105,83){\makebox(0,0)[r]{\small $x$}}
  \put(112,116){\line(0,1){25}}
  \put(160,116){\line(0,1){25}}
  \put(112,135){\vector(1,0){48}}
  \put(160,135){\vector(-1,0){48}}
  \put(136,144){\makebox(0,0){\small $w/2$}}
  \qbezier(86.54,43.46)(97.09,54)(112,54)
  \qbezier(112,54)(126.91,54)(137.46,43.46)
  \put(56,35){\makebox(0,0)[r]{\small $\mathrm{FoV}$}}
  \put(61,35){\vector(3,1){25}}
  \qbezier(143.30,80.61)(153.40,75.56)(161.50,67.50)
  \put(164,83){\makebox(0,0){\small $\theta$}}
 \end{picture}
 \caption{Horizontal cross-section showing the full field of view and the angle $\theta$ between the object edge and frame edge.}
 \label{fig:supp_fov_rotation_tolerance}
\end{figure}

We derive the $18.435^{\circ}$ orientation tolerance from the geometry in Fig.~\ref{fig:supp_fov_rotation_tolerance}. A centred object of width $w$ at distance $x$ fills half the image width, meeting the minimum span requirement in Sec.~\ref{sec:suppnew_suppl_methodology_viewpoint_finding}. The object's edge lies at an angle of $\arctan((w/2)/x)$ from the camera centreline. The camera can turn by the remaining angle $\theta$ before that edge reaches the image boundary. Substituting $w=x\sin(\mathrm{FoV}/2)/\sin(90^{\circ}-\mathrm{FoV}/2)$ cancels $x$ and gives
\begin{equation}
 \theta=\frac{\mathrm{FoV}}{2}-\arctan\!\left(
 \frac{\sin(\mathrm{FoV}/2)}{2\sin(90^{\circ}-\mathrm{FoV}/2)}
 \right).
 \label{eq:supp_fov_rotation_tolerance}
\end{equation}
At $\mathrm{FoV}=90^{\circ}$, $\theta\approx18.435^{\circ}$ is the orientation tolerance.

Overall success requires both position and orientation to pass. Let $N$ be the number of benchmark queries, $N_p$ the number passing position, and $N_{pr}$ the number passing both position and orientation. The reported accuracies are
\begin{equation}
 \mathrm{Acc}_{p}=\frac{N_p}{N},
 \mathrm{Acc}_{r\mid p}=\frac{N_{pr}}{N_p},
 \mathrm{Acc}_{\mathrm{overall}}=\frac{N_{pr}}{N}.
\end{equation}
We report a mean error of $\infty$ when no prediction passes.

\subsection{WhereNext Evaluation Prompts}
\label{sec:suppl_models_prompts}

Both single-step prompts ask the model to return one structured \texttt{<answer>} block. The target description, requested side, and depth limits for each query are substituted into \texttt{\{OOI\}}, \texttt{\{side\}}, and \texttt{\{depth\_min\}/\{depth\_max\}}.

\subsubsection{View-Relative Sides: Answer Only}
\label{sec:suppnew_prompt_view_relative_answer_only}
\begin{quote}
\small
Given the aligned RGB and depth images, propose a relative camera pose to view the \texttt{\{OOI\}}’s \texttt{\{side\}} side, taking its most visible initial side as front and left/right from the viewer’s perspective.

The resultant camera view must have no occlusion of the \texttt{\{OOI\}}. The entirety of the object must be visible within the resultant image, with its projected bounding box spanning at least 50\% of the image width or height, whichever proportion is larger. The depth image is scaled linearly from white at \texttt{\{depth\_min\}} metres to near-black at \texttt{\{depth\_max\}} metres, and black for farther distances.

Use the initial camera's optical centre as the origin: +x right, +y up, +z through the image centre into the scene. Give translation [x,y,z] in metres and rotation [rx,ry,rz] in degrees using the right-hand rule. Apply extrinsic Y-X-Z rotations, then translate along the rotated axes. For example, ry=-90 and z=1 turns right and moves one metre toward the initial camera's right.

Answer with only one answer block indicated by \texttt{\textless{}answer\textgreater{}} ... \texttt{\textless{}/answer\textgreater{}}. Use each applicable field once; numbers must be finite and confidence, c within [0,1]. Below are examples of the expected answer format. Replace every placeholder with a numeric value. Confidence must be a single number without brackets. Use literal \texttt{\textless{}answer\textgreater{}} and \texttt{\textless{}/answer\textgreater{}} tags. Answer unreachable only if no camera pose can satisfy the requested view.

Reachable example:
\begin{verbatim}
<answer>
decision: reachable
translation_m: [x, y, z]
rotation_deg: [rx, ry, rz]
confidence: c
</answer>
\end{verbatim}

Unreachable example:
\begin{verbatim}
<answer>
decision: unreachable
confidence: c
</answer>
\end{verbatim}
\end{quote}

\subsubsection{Intrinsic Sides: Answer Only}
\label{sec:suppnew_prompt_intrinsic_answer_only}
\begin{quote}
\small
Given the aligned RGB and depth images, propose a relative camera pose to view the \texttt{\{OOI\}}’s intrinsic \texttt{\{side\}} side.

The resultant camera view must have no occlusion of the \texttt{\{OOI\}}. The entirety of the object must be visible within the resultant image, with its projected bounding box spanning at least 50\% of the image width or height, whichever proportion is larger. The depth image is scaled linearly from white at \texttt{\{depth\_min\}} metres to near-black at \texttt{\{depth\_max\}} metres, and black for farther distances.

Use the initial camera's optical centre as the origin: +x right, +y up, +z through the image centre into the scene. Give translation [x,y,z] in metres and rotation [rx,ry,rz] in degrees using the right-hand rule. Apply extrinsic Y-X-Z rotations, then translate along the rotated axes. For example, ry=-90 and z=1 turns right and moves one metre toward the initial camera's right.

Answer with only one answer block indicated by \texttt{\textless{}answer\textgreater{}} ... \texttt{\textless{}/answer\textgreater{}}. Use each applicable field once; numbers must be finite and confidence, c within [0,1]. Below are examples of the expected answer format. Replace every placeholder with a numeric value. Confidence must be a single number without brackets. Use literal \texttt{\textless{}answer\textgreater{}} and \texttt{\textless{}/answer\textgreater{}} tags. Answer unreachable only if no camera pose can satisfy the requested view.

Reachable example:
\begin{verbatim}
<answer>
decision: reachable
translation_m: [x, y, z]
rotation_deg: [rx, ry, rz]
confidence: c
</answer>
\end{verbatim}

Unreachable example:
\begin{verbatim}
<answer>
decision: unreachable
confidence: c
</answer>
\end{verbatim}
\end{quote}

\subsection{Path Planning}
\label{sec:supp_path_planning}
To connect the initial camera to the predicted pose, we use the known object locations and scene layout to plan a 3D path with the Open Motion Planning Library (OMPL)~\cite{sucan2012ompl}.

\subsection{Agentic Inference Evaluation}
\label{sec:suppnew_agentic_suppl}
We evaluate each model using the ViewAgent pipeline described in Sec.~\ref{sec:suppl_agentic_integration}, with the prompts in Sec.~\ref{sec:suppl_agentic_prompts}. We set GPT-6 Luna's reasoning effort to \texttt{none}. When the agent stops, we score its final camera pose using the same criteria as for single-step prediction (Sec.~\ref{sec:supp_scoring_details}).

\subsubsection{Agentic Evaluation Prompts}
\label{sec:suppl_agentic_prompts}
Both agentic prompts use the same move-and-observe loop. The relative-side prompt defines front from the initial image, while the intrinsic-side prompt uses the object's intrinsic front. For each query, we fill \texttt{\{OOI\}} with the target description and \texttt{\{side\}} with the requested side. We set the depth limits \texttt{\{depth\_min\}} and \texttt{\{depth\_max\}} to 0 and 10\,m, respectively, and the move budget \texttt{\{max\_moves\}} to 10.

\subsubsection{Relative-side Prompt}
\label{sec:suppl_agentic_relative_front_prompt}
\begin{quote}
\small\raggedright
Show the \texttt{\{side\}} side of \texttt{\{OOI\}} shown in the INITIAL image. FRONT is its largest visible face initially. LEFT/RIGHT are the viewer’s left/right when facing FRONT. TOP/BOTTOM follow the object’s orientation. Keep tracking the same object and keep these labels fixed.

RGB-D pairs are chronological: first = INITIAL, latest = CURRENT.
Depth: white = \texttt{\{depth\_min\}} m, near-black = \texttt{\{depth\_max\}} m; black = farther/invalid.
Keep the whole target visible, minimally occluded, and spanning at least half
the image width or height. Stop when the CURRENT view meets these goals.
Otherwise use the history to make one small adjustment. If you lose the target,
try to recover it before continuing.

Every move starts from the CURRENT camera:
translation\_m = [right, up, forward] in metres; negatives reverse direction.
rotation\_deg = [tilt up, turn left, 0] in degrees; negatives tilt down/turn right.
Translate along the CURRENT image axes, then turn left/right followed by tilt
about those same fixed axes. Rotation does not change translation direction.
Translation alone or rotation alone is allowed. No roll.

You have \texttt{\{max\_moves\}} attempts; invalid replies consume one.
Give one explanation sentence, then exactly one \textless{}answer\textgreater{} block:

Movement example (illustrative):
\begin{verbatim}
<answer>
decision: reachable
translation_m: [0.25, 0.0, 0.5]
rotation_deg: [-5.0, -15.0, 0.0]
confidence: 0.8
</answer>
\end{verbatim}

If unreachable:
\begin{verbatim}
<answer>
decision: unreachable
confidence: 0.4
</answer>
\end{verbatim}

To stop, use decision: satisfied with confidence only. With no attempts left,
use satisfied or budget\_exhausted, with confidence only.
Use finite numbers; confidence must be between 0 and 1.

\end{quote}

\subsubsection{Intrinsic-side Prompt}
\label{sec:suppl_agentic_intrinsic_front_prompt}
\begin{quote}
\small\raggedright
Show the \texttt{\{side\}} side of \texttt{\{OOI\}} shown in the INITIAL image. FRONT is the object’s natural or functional front, independent of the camera view. LEFT/RIGHT follow the object’s own perspective; TOP/BOTTOM follow its orientation. Keep tracking the same object and keep these labels fixed.

RGB-D pairs are chronological: first = INITIAL, latest = CURRENT.
Depth: white = \texttt{\{depth\_min\}} m, near-black = \texttt{\{depth\_max\}} m; black = farther/invalid.
Keep the whole target visible, minimally occluded, and spanning at least half
the image width or height. Stop when the CURRENT view meets these goals.
Otherwise use the history to make one small adjustment. If you lose the target,
try to recover it before continuing.

Every move starts from the CURRENT camera:
translation\_m = [right, up, forward] in metres; negatives reverse direction.
rotation\_deg = [tilt up, turn left, 0] in degrees; negatives tilt down/turn right.
Translate along the CURRENT image axes, then turn left/right followed by tilt
about those same fixed axes. Rotation does not change translation direction.
Translation alone or rotation alone is allowed. No roll.

You have \texttt{\{max\_moves\}} attempts; invalid replies consume one.
Give one explanation sentence, then exactly one \textless{}answer\textgreater{} block:

Movement example (illustrative):
\begin{verbatim}
<answer>
decision: reachable
translation_m: [0.25, 0.0, 0.5]
rotation_deg: [-5.0, -15.0, 0.0]
confidence: 0.8
</answer>
\end{verbatim}

If unreachable:
\begin{verbatim}
<answer>
decision: unreachable
confidence: 0.4
</answer>
\end{verbatim}

To stop, use decision: satisfied with confidence only. With no attempts left,
use satisfied or budget\_exhausted, with confidence only.
Use finite numbers; confidence must be between 0 and 1.

\end{quote}

\end{document}